\pdfoutput=1
\documentclass{article}

\usepackage[T1]{fontenc}
\usepackage{microtype}
\usepackage{graphicx}
\usepackage{subcaption}
\usepackage{booktabs}
\usepackage{multirow}
\usepackage{xspace}
\usepackage{listings}
\usepackage[scaled=0.92]{helvet}   
\usepackage{tikz}
\usepackage{fontawesome5}   
\usetikzlibrary{arrows.meta,positioning,fit,calc,backgrounds,shapes.misc,decorations.pathreplacing}
\usepackage{hyperref}

\usepackage[preprint]{icml2026}

\usepackage{amsmath}
\usepackage{amssymb}
\usepackage{mathtools}
\usepackage{amsthm}
\usepackage[capitalize,noabbrev]{cleveref}
\usepackage{algorithm}
\usepackage{algorithmic}

\usepackage{pifont}
\usepackage{xcolor}
\usepackage{colortbl}
\usepackage{enumitem}

\newcommand{\method}{3DProgramWorld\xspace}
\newcommand{\pw}{PointWorld\xspace}
\newcommand{\unitas}{UNITAS\xspace}
\newcommand{\llm}{LLM\xspace}
\newcommand{\cm}{\,cm\xspace}
\newcommand{\Tset}{\textit{Test}\xspace}   
\newcommand{\D}[1]{\textit{D#1}\xspace}    

\newcommand{\ie}{i.e.\xspace}

\newcommand{\learn}{\texttt{learn}\xspace}
\newcommand{\predict}{\texttt{predict}\xspace}

\definecolor{tbdred}{HTML}{D7263D}
\definecolor{newgreen}{HTML}{1A8F3C}
\definecolor{alignblue}{HTML}{1A5FB4}
\newcommand{\alignadd}[1]{#1}

\newcommand{\ptwo}[1]{#1}

\newif\ifreviewmarkup
\reviewmarkupfalse
\ifreviewmarkup
  \newcommand{\new}[1]{\textcolor{tbdred}{#1}}
  \newcommand{\newg}[1]{{\setlength{\fboxsep}{0.8pt}\colorbox{newgreen!22}{\textcolor{newgreen}{#1}}}}
  \newcommand{\newgt}[1]{\textcolor{newgreen}{#1}}
\else
  \newcommand{\new}[1]{#1}
  \newcommand{\newg}[1]{#1}
  \newcommand{\newgt}[1]{#1}
\fi

\definecolor{cOurs}{HTML}{1F5FAD}
\definecolor{cOursLight}{HTML}{93B8E3}
\definecolor{cPW}{HTML}{E8822A}
\definecolor{cLLM}{HTML}{6A4BB0}
\definecolor{cSim}{HTML}{2E9E6A}
\definecolor{cData}{HTML}{5E5E5E}
\definecolor{cInk}{HTML}{1F2328}
\definecolor{cMuted}{HTML}{57606A}
\definecolor{cGrid}{HTML}{E3E6EA}

\colorlet{cOursRow}{cOurs!12}
\newcommand{\ourrow}{\rowcolor{cOursRow}}

\newcommand{\nexp}{\textsc{no-exp}\xspace}

\icmltitlerunning{3DProgramWorld: Learning Programmatic World Models for Dense 3D Dynamics}

\begin{document}

\twocolumn[
  \icmltitle{3DProgramWorld \\ Learning Programmatic World Models for Dense 3D Dynamics}
  \vskip -0.20in
  {\centering\small Project page: \href{https://alibahri94.github.io/3DProgramWorld/}{\mbox{alibahri94.github.io/3DProgramWorld}}\par}
  \vskip 0.068in

  \icmlsetsymbol{equal}{*}
  \begin{icmlauthorlist}
    \icmlauthor{Ali Bahri}{aff1}
    \icmlauthor{Hongliang Li}{aff1}\\
    \icmlauthor{Mehrdad Noori}{aff1}
    \icmlauthor{Mahdi Beitollahi}{aff3}
    \icmlauthor{Sobhan Hemati}{aff1}
    \icmlauthor{Mehdi Setayesh}{aff1}
    \icmlauthor{Jie Chuai}{aff2}
    \icmlauthor{Zhitang Chen}{aff2}
  \end{icmlauthorlist}
  \icmlaffiliation{aff1}{Huawei Noah’s Ark Lab, Canada}
  \icmlaffiliation{aff2}{Huawei Noah’s Ark Lab, Hong Kong SAR, China}
  \icmlaffiliation{aff3}{Queen’s University, Canada}
  \icmlcorrespondingauthor{Ali Bahri}{alibahri.72.dl.k@gmail.com}
  \icmlkeywords{world models, code generation, large language models, robot manipulation, 3D point flow}

  \vskip 0.05in
\begin{center}
\includegraphics[width=0.98\textwidth]{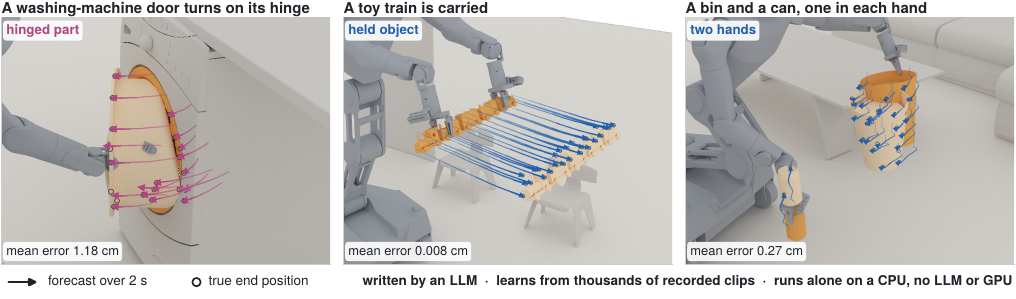}
\end{center}
\vspace{-1.1em}
\captionof{figure}{\textbf{Readable code that forecasts how every point moves.} In \method, an LLM generates a program whose \learn fits it to thousands of recorded clips, enabling standalone CPU inference. Shown are forecasts on three selected test clips from unseen BEHAVIOR-1K episodes (light: ground-truth poses after 2\,s). The median test error is 0.009\,cm.}
\label{fig:teaser}
  \vskip 0.02in
]

\printAffiliationsAndNotice{}

\begin{abstract}

Predicting 3D point motion under robot actions is essential for anticipating and planning physical interactions. Neural world models learn these dynamics implicitly from large-scale interaction data, including physical and geometric relationships that are already known. We instead study programmatic world models: executable programs that map 3D observations and robot actions to future point positions. We propose \method, to our knowledge, the first such framework for dense, action-conditioned 3D dynamics. A large language model (LLM) leverages its physical knowledge to write the program, including its own learning algorithm, which fits the program to thousands of recorded clips beyond the LLM's context. The program encodes physical and geometric rules and learns from data which objects move and how they move. The LLM refines the program by analyzing its errors and designing targeted physical experiments. On BEHAVIOR-1K, the program achieves a lower mean error than \pw, a neural world model trained on approximately two million trajectories, while learning from substantially less data and running on a CPU without an LLM or simulator. \new{On RoboTwin, it achieves a lower moving-point error than UNITAS, a 3D world-action model trained on about 27{,}000 episodes, while learning from about 1{,}900 episodes.} These results demonstrate that the physical knowledge of LLMs can be leveraged to construct 3D world models with substantially less interaction data.

\end{abstract}

\section{Introduction}
\label{sec:intro}

A world model for robotic manipulation answers a fundamental question: given a robot's planned actions, how will each part of the scene evolve over time? The most accurate predictions to date come from neural networks trained on large-scale interaction data. \pw~\cite{huang2026pointworld}, for example, predicts the 3D motion of every observed point given an initial point cloud and the robot's planned motion, after being trained on approximately two million trajectories. Its knowledge is implicitly encoded in its network weights, making it difficult to directly inspect or modify, while even well-established physical and geometric relationships must be learned from interaction data. Moreover, with 1.3 billion parameters, it requires a GPU at inference time, which not every robot has.

Programmatic world models, often called code world models, offer a contrasting approach. An LLM writes the transition function of an environment as executable code~\cite{tang2024worldcoder,dainese2024generating,piriyakulkij2025poeworld,khan2026onelife,lehrach2026code}, yielding an explicit representation that operates independently of the LLM. Two fundamental limitations have restricted the applicability of such models to dense 3D dynamics. First, the LLM itself serves as the learner\new{, or a fixed optimizer fits only a few constants of its code}. Whether the transitions originate from a dataset or from the model's own interactions with a simulated environment, the LLM must process them to infer rules and constants. Forecasting dynamics from raw 3D observations requires knowledge acquired across thousands of scenes, and scaling this learning process to such data requires extensive LLM use, which is prohibitively expensive under a limited API budget. Second, models learned from recorded data see only what the robot did, not what would have occurred under alternative actions; for example, how a grasped object falls upon release is revealed only by physical intervention. As a result, they may fail on new plans, although forecasting new plans is the main purpose of a world model.

\method (\newg{\cref{fig:method}}) addresses both limitations by separating world model design from data-driven learning and incorporating physical experimentation into the design process. The LLM acts as the designer and the generated program as the learner. It draws on its physical knowledge to synthesize the entire world model as a Python program comprising two functions, $\learn(\text{data})\to\theta$ and $\predict(\theta,\text{input})\to\text{forecast}$. The learning algorithm is an integral part of the generated program and, in our final implementation, incorporates decision forests for selecting among candidate scene interpretations, geometric part templates, and a memory of previously observed cases. The program learns from thousands of recorded clips within a sandbox, while the LLM never processes these data directly and receives only feedback on the program's predictive performance. Over many practice rounds, it sees how well the program predicts practice clips it did not learn from (cross-validation) and which clips it predicts worst, and it can run \emph{probes}, short pieces of debugging code that print what the program computes on chosen clips, to find out why the program fails. The amount of data from which the world model learns is therefore decoupled from the cost of using the LLM: processing additional data requires CPU time rather than API calls. As with other programmatic world models, the resulting model remains explicit and standalone, taking the form of a readable program that runs on a CPU, independently of the LLM.

To address the second limitation, the LLM also designs \emph{interventions}: experiments that show physical outcomes the recordings do not contain. These interventions --- such as releasing a grasp, freezing an arm, or stopping the robot --- are executed in the OmniGibson simulator~\cite{li2024behavior}, starting from the exact recorded state of the corresponding clip, so that each experiment asks a what-if question about a real recorded scene. Because the simulator does not reproduce a recording exactly, each outcome is anchored to the original recording: the simulator contributes only the changes induced by the intervention, and its own errors do not enter the data. The program predicts the outcome of each experiment before it is revealed, like a hypothesis tested against an observation, which shows the LLM where its program's understanding fails; the outcome is then added to the practice data, so the program also learns how new plans play out. Following the practice phase, the best-performing program is frozen and evaluated once, independently of both the LLM and the simulator.


We evaluate \method on the challenging BEHAVIOR-1K benchmark~\cite{li2023behavior} for dense 3D dynamics prediction in household robotic manipulation. Despite learning from substantially less interaction data, the generated program achieves competitive prediction accuracy with \pw, providing near-exact predictions on the majority of unseen test clips (\newg{\cref{fig:teaser}}). \new{We further evaluate it on the RoboTwin benchmark of UNITAS~\cite{wang2026unitas}, a 3D world-action model, where the program achieves a lower moving-point error while learning from about 1{,}900 episodes rather than about 27{,}000.} Moreover, inference relies entirely on executable code, enabling efficient CPU-only prediction without requiring a GPU on the robot. Our results further demonstrate the importance of integrating data-driven learning into programmatic world models, while physical experimentation during model development improves generalization to previously unseen robot action plans. These findings demonstrate that executable programs can learn complex 3D dynamics from less data and match the accuracy of large-scale neural networks.
\noindent Our contributions are:
\begin{itemize}[leftmargin=*,itemsep=1pt,topsep=2pt]
\item We introduce the first LLM-generated, standalone programmatic world model for dense, action-conditioned 3D point flow. The generated program incorporates its own learning algorithm, enabling it to learn from thousands of recorded clips using CPU time rather than additional LLM calls.

\item We introduce an experiment-driven model discovery framework that enables the LLM to design physical interventions, improving the generalization of the generated world models to action plans that were never recorded.

\item On BEHAVIOR-1K, the frozen program achieves competitive accuracy with \pw, obtaining a lower mean error across all evaluation sets, \new{and on RoboTwin it achieves a lower moving-point error than UNITAS,} while learning from substantially less data and enabling CPU-only inference without requiring a GPU on the robot.
\end{itemize}

\section{Related Work}
\label{sec:related}

World models for robotic manipulation predict how a scene evolves in response to a robot's actions. We categorize these models according to which component learns from the data, as this determines how much data the model can use, whether its acquired knowledge is interpretable, and which components are required at inference.

\textbf{Neural 3D world models.} Learned 3D dynamics models differ primarily in the type of state they predict. Object-level models predict rigid motions of point clouds~\cite{byravan2017se3nets}, while particle-based models predict the motion of sparse particles using graph networks~\cite{li2019learning,sanchezgonzalez2020gns}, with specialized approaches for packing, ropes, cloth, and mixed materials~\cite{ai2024robopack,zhang2024adaptigraph,zhang2025pgnd,huang2025particleformer}. Dense models predict the motion of every observed pixel or point~\cite{guo2026flowdreamer}, making them the most closely related to our approach. \pw~\cite{huang2026pointworld}, trained on approximately two million trajectories, predicts the motion of every observed point given a point cloud and the robot's planned motion, and establishes the BEHAVIOR-1K~\cite{li2023behavior} point-flow benchmark that we adopt unchanged. 3D Point World Models~\cite{peri2026threedpwm} complete partial point clouds before predicting point velocities, while UNITAS~\cite{wang2026unitas} jointly predicts point displacements and robot actions from multi-view images. In all these approaches, the underlying structure of the problem --- which points move together, which part a gripper holds, and where a hinge lies --- is learned implicitly through gradient descent. The acquired knowledge cannot be directly inspected or edited, prediction accuracy improves with the scale of the training data, and inference relies on GPU computation.

\textbf{Programmatic world models.} Programmatic world models make the underlying structure explicit: an LLM writes the model as executable code, which runs independently of the LLM. Most existing approaches model games or grid worlds in which symbolic states are given. The LLM reads transitions presented in its prompt and writes the corresponding rules and constants~\cite{tang2024worldcoder,dainese2024generating,lehrach2026code}, or gathers transitions through its own interactions with the environment, as in Memento~3~\cite{zhao2026memento}, which compiles a rulebook into code. Learning is therefore performed by the LLM itself: it is limited to the data the model processes, its cost increases with every additional transition, and the state must be explicitly provided rather than perceived. Two recent directions move part of the learning outside the LLM. In the first, the LLM writes many small programs or one parametric program, and a fixed optimizer fits their weights or few constants to additional data, for object-level games~\cite{piriyakulkij2025poeworld,khan2026onelife}, 2D physics videos~\cite{tang2025proggen}, or low-dimensional control tasks~\cite{bai2026visualpatchworld}. In the second, EMPIRIC~\cite{liang2026empiric} extends a physics engine with generated mechanisms and selects robot experiments whose outcomes are used to estimate a small number of parameters through Bayesian inference, while retaining the agent in the loop at inference. In both directions, the learning algorithm is fixed in advance by the method rather than written by the LLM, and it fits only the weights or constants of the generated code. Furthermore, the predicted states are limited to symbolic representations, low-dimensional states, or object poses; none of these approaches predicts dense 3D point displacements from perceived scenes.

\textbf{This work.} We combine the explicit, standalone nature of programmatic world models with the ability of neural world models to learn from large-scale data. Unlike prior programmatic approaches, the LLM generates not only the world model but also its learning algorithm, enabling the program to learn from large amounts of recorded 3D data outside the LLM's context. In contrast to the gameplay-based exploration of Memento~3 and the parameter estimation experiments of EMPIRIC, our experiments involve interventions on recorded scenes, such as modifying the robot's action plan. Their outcomes guide the LLM in refining the program and serve as training data for the program itself, helping it generalize to robot plans that were never recorded. At inference, only the resulting code runs on a CPU to predict dense 3D point displacements from perceived scenes. \Cref{fig:budget} compares this design with the conventional programmatic approach, in which the LLM itself learns through interactions with a simulator.

\section{\method}
\label{sec:method}

\definecolor{cFigData}{HTML}{B8741A}
\begin{figure*}[t]
\centering
\newcommand{\figcard}[7]{%
  \begin{scope}
    \clip[rounded corners=3pt] (#1,#2) rectangle (#3,#4);
    \fill[white] (#1,#2) rectangle (#3,#4);
    \fill[#5!13] (#1,#4-0.42) rectangle (#3,#4);
  \end{scope}
  \draw[#5!80, line width=0.6pt, rounded corners=3pt] (#1,#2) rectangle (#3,#4);
  \draw[#5!35, line width=0.4pt] (#1,#4-0.42) -- (#3,#4-0.42);
  \if\relax\detokenize{#7}\relax
    \node[fttl, text=#5] at (#1+0.15,#4-0.21) {#6};
  \else
    \node[circle, fill=#5, text=white, font=\sffamily\bfseries\fontsize{6.2}{6.6}\selectfont, inner sep=0pt, minimum size=0.31cm] at (#1+0.27,#4-0.21) {#7};
    \node[fttl, text=#5] at (#1+0.5,#4-0.21) {#6};
  \fi}
\newcommand{\figbadge}[5]{%
  \fill[#3!10] (#1) circle (#2); \draw[#3!45, line width=0.5pt] (#1) circle (#2);
  \node[text=#3, inner sep=0pt, font=\fontsize{#5}{#5}\selectfont] at (#1) {#4};}
\newcommand{\kw}[1]{\textcolor{cLLM}{\textbf{#1}}}
\newcommand{\fn}[1]{\textcolor{cOurs}{\textbf{#1}}}
\begin{tikzpicture}[
  text=cInk,
  >={Stealth[length=1.6mm,width=1.3mm]},
  fttl/.style={font=\sffamily\bfseries\fontsize{7.5}{8.6}\selectfont, anchor=west, inner sep=0pt},
  fbody/.style={font=\sffamily\fontsize{6.8}{8}\selectfont, anchor=west, inner sep=0pt},
  fnote/.style={font=\sffamily\fontsize{6.3}{7.4}\selectfont, text=cMuted, inner sep=0pt, align=center},
  fcode/.style={font=\ttfamily\fontsize{5.4}{6.4}\selectfont, anchor=north west, inner sep=0pt, align=left},
  item/.style={font=\sffamily\fontsize{6.4}{7.4}\selectfont, anchor=west, inner sep=0pt},
  tag/.style={fill=white, fill opacity=0.92, text opacity=1, rounded corners=1pt, inner sep=1.2pt,
              font=\sffamily\bfseries\fontsize{6}{7}\selectfont, text=#1, anchor=north west},
  arr/.style={->, line width=0.65pt, draw=#1},
  alabel/.style={font=\sffamily\fontsize{6.3}{7.4}\selectfont, text=#1, inner sep=1pt},
  zone/.style={draw=cMuted!55, dashed, rounded corners=6pt, line width=0.6pt},
  zlabel/.style={font=\sffamily\bfseries\fontsize{7}{8}\selectfont, text=cMuted, anchor=south west, inner sep=1pt},
]
\draw[zone] (-0.05,-0.95) rectangle (13.85,4.85);
\node[zlabel] at (0.0,4.87) {PRACTICE \textmd{--- with the LLM and the simulator}};
\draw[zone] (14.0,-0.95) rectangle (17.05,4.85);
\node[zlabel] at (14.05,4.87) {TEST \textmd{--- the program alone}};
\fill[cGrid!65, rounded corners=5pt] (7.55,-0.62) rectangle (13.77,4.56);
\node[font=\sffamily\bfseries\fontsize{6.5}{7.5}\selectfont, text=cMuted, anchor=north west, inner sep=0pt] at (7.68,4.5) {LAB};

\figcard{0.1}{-0.45}{2.5}{4.3}{cLLM}{Designer}{}
\figbadge{1.3,3.22}{0.45}{cLLM}{\faBrain}{13}
\node[fnote] at (1.3,2.59) {LLM};
\foreach \ic/\w [count=\i from 0] in {\faCode/the program, \faSearch/probes, \faFlask/experiments} {
  \fill[cLLM!12, rounded corners=1.5pt] (0.32,1.95-0.4*\i) rectangle ++(0.3,0.3);
  \node[text=cLLM, inner sep=0pt, font=\fontsize{6}{6}\selectfont] at (0.47,2.1-0.4*\i) {\ic};
  \node[item] at (0.75,2.1-0.4*\i) {\textbf{\w}};
}
\node[text=tbdred, inner sep=0pt, font=\fontsize{6.4}{6.4}\selectfont] at (0.47,0.30) {\faEyeSlash};
\node[fnote, anchor=west, align=left] at (0.72,0.30) {never sees\\the point data};

\figcard{2.85}{1.85}{7.3}{4.3}{cOurs}{The program $\pi$}{1}
\node[font=\sffamily\fontsize{6.2}{7}\selectfont, text=cMuted, anchor=east, inner sep=0pt] at (7.17,4.09) {Python + NumPy};
\fill[cOurs!5, rounded corners=2pt] (3.0,1.93) rectangle (7.18,3.81);
\node[fcode] at (3.1,3.75) {%
\kw{def} \fn{learn}(practice, library):\\
\ \ $\theta$ = State()\\
\ \ $\theta$.forests = fit\_forests(practice)\\
\ \ $\theta$.cases = parts(practice + library)\\
\ \ \kw{return} $\theta$\\[2pt]
\kw{def} \fn{predict}($\theta$, x):\\
\ \ moves = possible\_moves(x, $\theta$.cases)\\
\ \ \kw{return} $\theta$.forests.choose(x, moves)};

\figcard{2.85}{-0.45}{7.3}{1.55}{cFigData}{Data --- for \texttt{learn} only}{}
\node[font=\sffamily\bfseries\fontsize{6.5}{7.5}\selectfont, text=cFigData, anchor=east, inner sep=0pt] at (7.17,1.34) {$\approx$\,23\,M points};
\node[inner sep=0pt, anchor=north west] at (3.015+1.04*0,1.05) {\includegraphics[width=1.0cm,height=0.75cm]{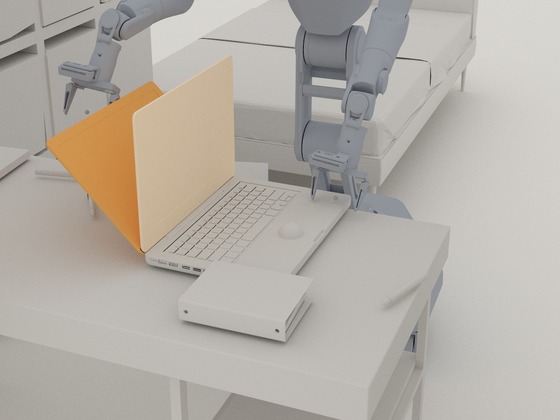}};
\node[inner sep=0pt, anchor=north west] at (3.015+1.04*1,1.05) {\includegraphics[width=1.0cm,height=0.75cm]{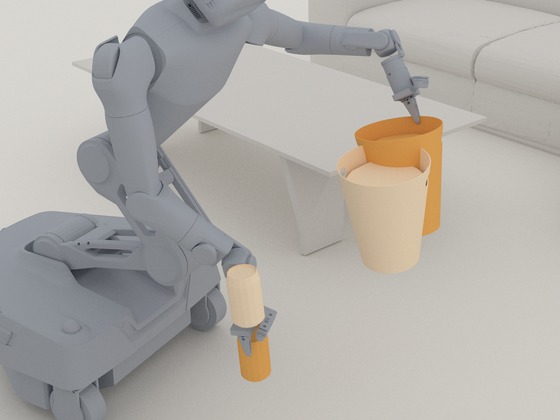}};
\node[inner sep=0pt, anchor=north west] at (3.015+1.04*2,1.05) {\includegraphics[width=1.0cm,height=0.75cm]{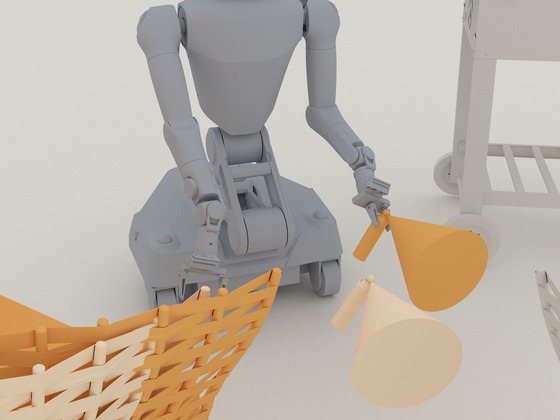}};
\node[inner sep=0pt, anchor=north west] at (3.015+1.04*3,1.05) {\includegraphics[width=1.0cm,height=0.75cm]{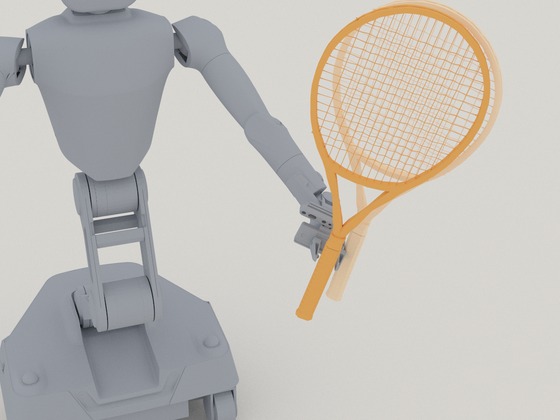}};
\node[fnote, font=\sffamily\fontsize{6.2}{7}\selectfont] at (5.075,-0.04) {clips \,$\cdot$\, scene structure \,$\cdot$\, library \,$\cdot$\, experiments};

\figcard{7.7}{1.85}{10.2}{4.3}{cInk}{Sandbox}{2}
\node[text=cMuted, inner sep=0pt, font=\fontsize{6.4}{6.4}\selectfont] at (9.98,4.09) {\faLock};
\node[fnote] at (8.95,3.66) {5-fold, by episode};
\foreach \i in {0,1,2,3} \fill[cOurs!22, rounded corners=0.8pt] (7.9+0.41*\i,3.22) rectangle ++(0.37,0.22);
\fill[cOurs!85, rounded corners=0.8pt] (7.9+1.64,3.22) rectangle ++(0.37,0.22);
\node[fnote, text=cOurs!80!black, font=\ttfamily\fontsize{5.8}{6.6}\selectfont] at (8.7,3.06) {learn};
\node[fnote, text=cOurs!80!black, font=\ttfamily\fontsize{5.8}{6.6}\selectfont] at (9.725,3.06) {predict};
\node[fnote] at (8.95,2.62) {score};
\node[font=\sffamily\fontsize{6.6}{7.4}\selectfont, fill=cGrid!70, rounded corners=2pt, inner sep=3pt] at (8.95,2.27) {$S$ = moving $+\,5\times$all};

\figcard{10.5}{1.85}{13.62}{4.3}{cInk}{Feedback}{3}
\node[inner sep=0pt, anchor=north] (fp) at (12.06,3.76) {\includegraphics[width=2.9cm]{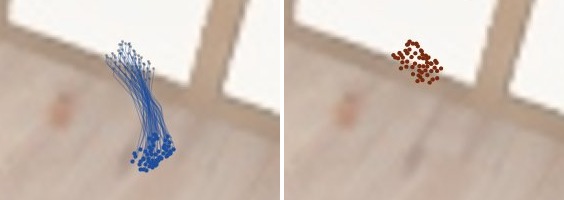}};
\node[tag=cOurs, anchor=south west] at ($(fp.south west)+(0.03,0.03)$) {truth};
\node[tag=cPW!85!black, anchor=south west] at ($(fp.south)+(0.05,0.03)$) {prediction};
\foreach \ic/\w/\x/\y in {\faChartBar/scores/10.62/2.45, \faImage/worst clips/12.3/2.45, \faTerminal/probe output/10.62/2.09, \faBook/notebook/12.3/2.09} {
  \node[text=cInk!75, inner sep=0pt, font=\fontsize{6}{6}\selectfont, anchor=west] at (\x,\y) {\ic};
  \node[item] at (\x+0.3,\y) {\w};
}

\figcard{7.7}{-0.45}{13.62}{1.55}{cSim}{Experiments in the simulator}{4}
\figbadge{8.35,0.40}{0.36}{cSim}{\faFlask}{10}
\node[inner sep=0pt, anchor=north west] (ec) at (8.82,1.10) {\includegraphics[width=1.88cm,height=1.41cm]{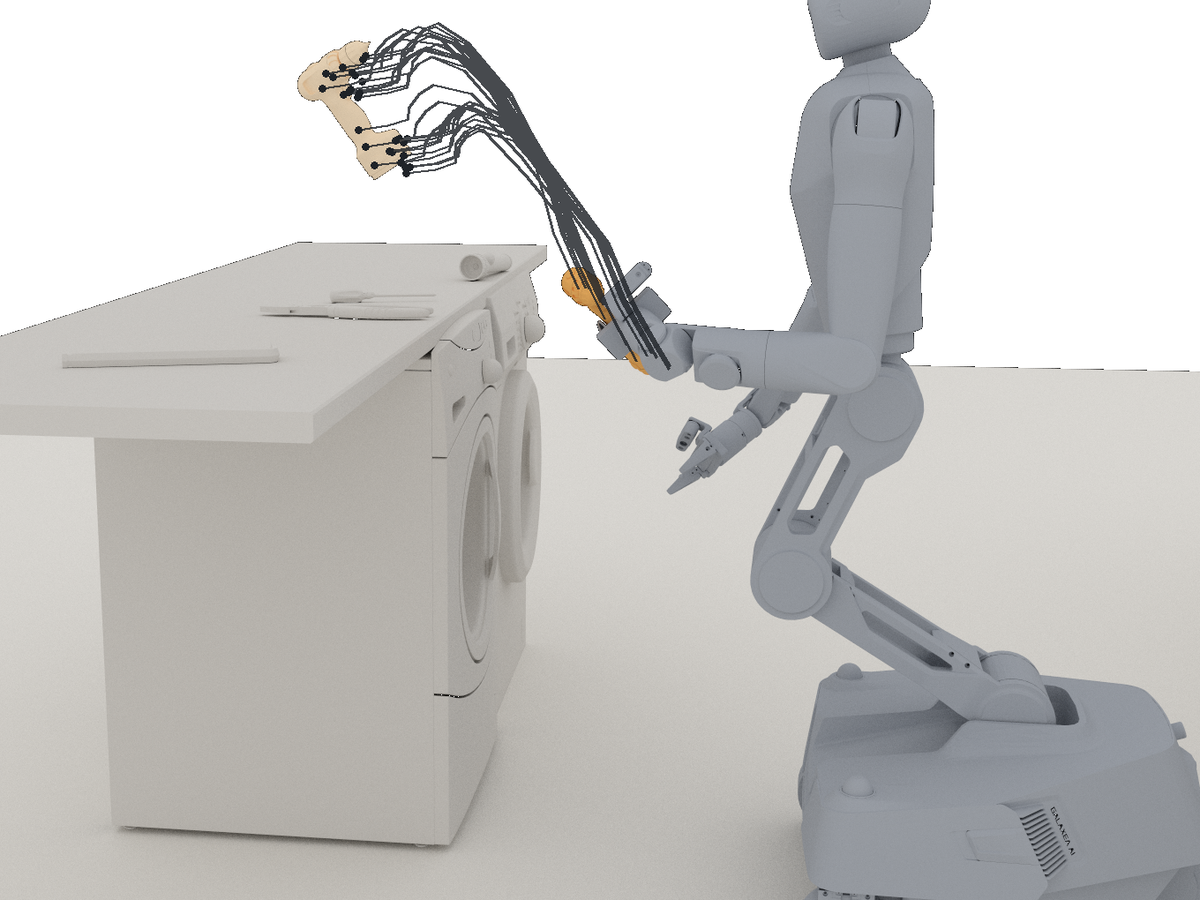}};
\node[inner sep=0pt, anchor=north west] (ee) at (11.50,1.10) {\includegraphics[width=1.88cm,height=1.41cm]{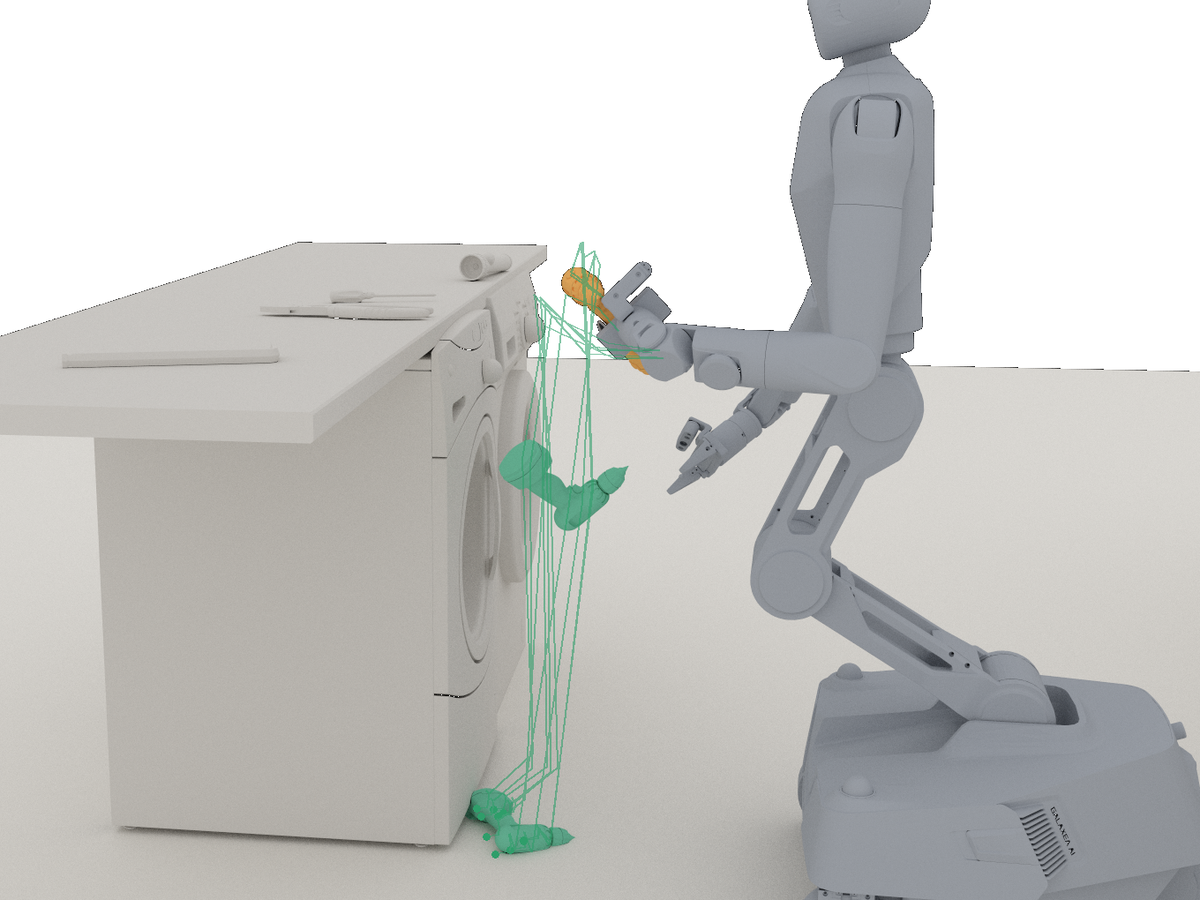}};
\node[tag=cInk, anchor=south west] at ($(ec.south west)+(0.03,0.03)$) {recorded};
\node[tag=cSim] at ($(ee.north west)+(0.03,-0.03)$) {experiment};
\draw[arr=cSim, line width=0.9pt] (10.78,0.40) -- (11.42,0.40);
\node[alabel=cSim, anchor=south, align=center] at (11.10,0.45) {gripper\\opens};

\figcard{14.15}{2.85}{16.9}{4.3}{cInk}{Freeze}{5}
\figbadge{14.55,3.60}{0.27}{cOurs}{\faSnowflake}{8}
\node[font=\sffamily\fontsize{6.8}{7.8}\selectfont, anchor=west, inner sep=0pt] at (14.92,3.60) {$\theta^{\star}\!=\texttt{learn}(\mathcal{D})$};
\node[fnote, font=\sffamily\fontsize{6.3}{6.9}\selectfont] at (15.525,3.14) {best version of\\\texttt{learn} and \texttt{predict}};
\figcard{14.15}{-0.45}{16.9}{2.5}{cOurs}{Standalone test}{}
\node[inner sep=0pt, anchor=north] (tf) at (15.525,2.0) {\includegraphics[height=1.35cm]{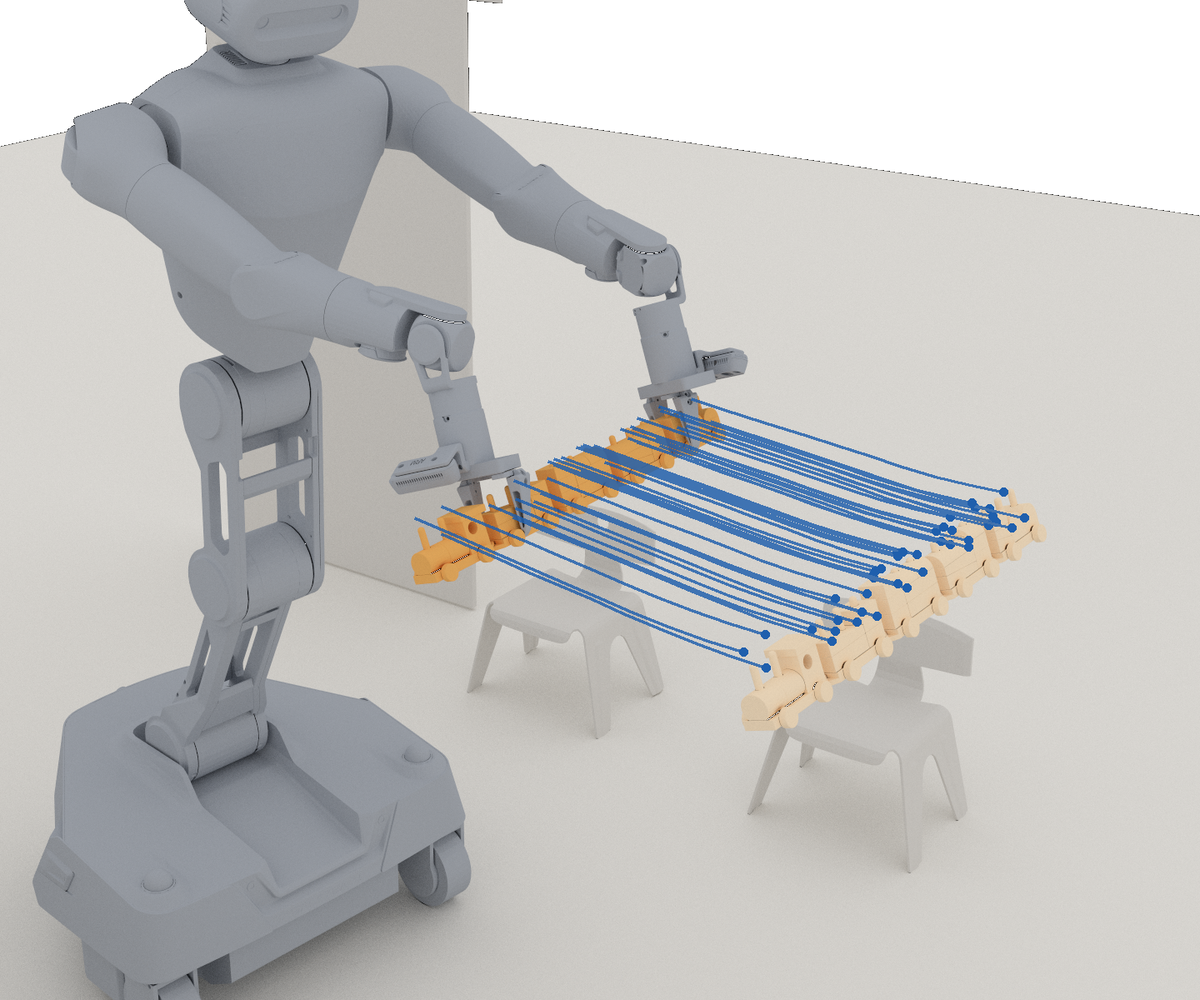}};
\node[tag=cOurs] at ($(tf.north west)+(0.03,-0.03)$) {forecast};
\node[font=\sffamily\fontsize{6.6}{7.4}\selectfont, inner sep=0pt] at (15.525,0.28) {$\hat P = \texttt{predict}(\theta^\star\!, x)$};
\node[fill=cOurs, text=white, rounded corners=2pt, inner sep=1.8pt, anchor=west,
      font=\sffamily\bfseries\fontsize{5.6}{6.4}\selectfont] at (14.24,-0.12) {\faCode\,code only};
\foreach \ic/\w/\x in {\faMicrochip/CPU/15.95} {
  \node[text=cOurs, inner sep=0pt, font=\fontsize{6}{6}\selectfont, anchor=west] at (\x,-0.12) {\ic};
  \node[item, font=\sffamily\fontsize{6}{7}\selectfont] at (\x+0.22,-0.12) {\w};
}

\draw[arr=cLLM] (2.5,2.1) -- (2.85,2.1);
\draw[arr=cLLM] (1.3,-0.45) -- (1.3,-0.78) -- (8.35,-0.78) -- (8.35,-0.45);
\draw[tbdred!85, dashed, line width=0.5pt] (2.5,0.30) -- (2.85,0.30);
\node[font=\fontsize{5.5}{5.5}\selectfont, text=tbdred, fill=white, inner sep=0.5pt] at (2.675,0.30) {\faTimes};
\draw[arr=cOurs] (7.3,3.2) -- (7.7,3.2);
\draw[arr=cFigData, line width=1.6pt] (7.3,0.9) -- (7.47,0.9) -- (7.47,2.4) -- (7.7,2.4);
\draw[arr=cInk] (10.2,2.6) -- (10.5,2.6);
\draw[arr=cOurs, dashed] (9.6,1.85) -- (9.6,1.55);
\node[alabel=cOurs, anchor=west] at (9.63,1.7) {forecast first};
\draw[arr=cSim] (7.7,0.4) -- (7.3,0.4);
\draw[arr=cSim] (13.0,1.55) -- (13.0,1.85);
\draw[arr=cInk] (12.1,4.3) -- (12.1,4.68) -- node[pos=0.7, alabel=cInk, below] {next round} (1.3,4.68) -- (1.3,4.3);
\draw[arr=cInk] (13.62,3.6) -- (14.15,3.6);
\draw[arr=cInk] (15.525,2.85) -- (15.525,2.5);
\end{tikzpicture}
\vspace{-0.4em}
\caption{\textbf{\method in five steps} (\cref{sec:program,sec:learnscore,sec:loop,sec:lab,sec:freeze}).
\new{(1)~The designer (\llm) generates an executable world model with its own learning algorithm. (2)~In a sandbox, \learn fits the program to data outside the designer's context, and the lab evaluates it through 5-fold cross-validation. (3)~The designer refines the program using feedback (illustrated by ground-truth and predicted motion on a failure case), probe outputs, and its notebook. (4)~When a simulator is available, experiments provide outcomes of unrecorded action plans, predicted before their outcomes are revealed. The illustrations show a recorded drill lift (dark: recorded motion; light: final position) and an experiment where the gripper opens and the drill falls (green). (5)~The best-performing program is frozen and evaluated independently on a CPU without an LLM. Moving parts in recorded clips are highlighted in orange.}}
\label{fig:method}
\vspace{-0.6em}
\end{figure*}

\method is a \emph{lab}, software that runs, scores and reports on code written by an LLM, in which the
LLM, the \emph{designer}, develops a world model for dense 3D point flow as a program. Development proceeds in practice rounds (\cref{fig:method}; \cref{alg:round} in the appendix) and comprises
five steps: the designer writes the world model as a program that carries its own learning algorithm, which can also
learn from a case memory, the simulator's scene structure and a case library (\cref{sec:program}); the lab runs the
program in a sandbox on the practice data and scores it by cross-validation (\cref{sec:learnscore}); the designer
receives feedback, runs probes and writes the next version (\cref{sec:loop}); it designs experiments that reveal what
recordings do not (\cref{sec:lab}); and after practice, the best version is frozen and tested once, without the
LLM (\cref{sec:freeze}). \newgt{Practice runs in stages, each a series of rounds that starts from the best version so far and
adds data or tools (\cref{sec:curves}).} \alignadd{Throughout, the designer sees only scores, feedback and the output of its own probes: the point data never enters its context, which is what keeps the cost of practice independent of how much data the program learns from.}

\subsection{A program with its own learning algorithm}
\label{sec:program}
We adopt two benchmarks without modification: the BEHAVIOR-1K~\cite{li2023behavior} benchmark used by \pw~\cite{huang2026pointworld} and the RoboTwin benchmark used by UNITAS~\cite{wang2026unitas}. Each clip comprises time steps $t=0,\dots,10$, spanning 2\,s on BEHAVIOR-1K and 1.2\,s on RoboTwin. At step~0, the world model receives an input $x$ consisting of the scene represented as a point cloud $P_0\in\mathbb{R}^{N\times3}$ with colors and normals, points on the robot, its \emph{planned} motion --- gripper poses, opening and closing commands, and joint targets for steps $0,\dots,10$ --- and the task ID, along with two RGB-D views for BEHAVIOR-1K. The model outputs $\hat P\in\mathbb{R}^{11\times N\times 3}$, representing the position of every point at every time step. The input $x$ contains no object names, segmentation, or labels. The \emph{moving} error, the metric used by both benchmarks, is the mean distance (cm) between predicted and ground-truth positions across point-time pairs in which points actually move, whereas the \emph{all-point} error averages over all evaluated point-time pairs. The definition of moving points, the evaluated time steps, and the averaging procedure follow the respective benchmark protocols.

The designer writes a single Python \new{program} $\pi$ that defines
$\learn(\text{practice}, \text{library})\to\theta$ and $\predict(\theta, x)\to\hat P$; every line is written by the
designer, and the program fits itself to the practice data $\mathcal{D}$, recorded clips with their true futures:
\begin{equation}
\theta=\learn_\pi(\mathcal{D}),\qquad \hat P=\predict_\pi(\theta,x).
\label{eq:split}
\end{equation}
The world model is thus \emph{a Python program, not a neural network}: it uses NumPy and SciPy only, trains no
network by gradient descent, and its fitted state $\theta$ (decision trees, part templates, stored cases and
constants) can be read and inspected. Its learning algorithm is part of the generated program: the designer decides
what is fitted, to which data and how. A frozen program, for instance, trains small decision
forests~\cite{breiman2001random}, which the designer implemented in NumPy, to choose between candidate readings of a
scene (which part a gripper holds, which contact drives a door), while the geometry and motion rules around these
choices are written explicitly. Beyond the practice data, the lab can give \learn the simulator's \emph{scene structure} of practice examples and a
\emph{case library} of further recordings, both for learning only, and the brief suggests keeping a \emph{case memory}
of seen cases; how each is used is decided by the designer's code.

\subsection{Evaluation in a sandbox}
\label{sec:learnscore}
The lab executes the program in a sandbox, an isolated process with access only to NumPy and SciPy and subject to time limits. A static check first rejects any access to files, the network, other processes, or dynamically generated code. Within these constraints, \learn may perform arbitrary computations on its data. These data include the practice data $\mathcal{D}$, the scene structure and case library when available (\cref{sec:program}), and, where a simulator is available, the outcomes of the designer's experiments (\cref{sec:lab}). The complete data are accessible to the program but never to the designer. On BEHAVIOR-1K, the program learns from about 23 million points, each tracked over 11 time steps (practice clips, experiments and library cases), whereas each prompt of the designer has 64--158k tokens and could not hold even one clip as numbers. The lab evaluates the program using 5-fold cross-validation at the episode level, executing \learn on four folds and \predict on the remaining fold. The lab's score, fixed in the brief and not changeable by the designer, is $S(\pi)=\overline{E}_{\text{moving}}+5\,\overline{E}_{\text{all}}$, combining the mean moving and all-point errors (\cref{sec:program}) across the held-out folds, with lower scores indicating better performance. The second term punishes a program that moves still points; since most points stay still, the all-point error is several times smaller than the moving error, and the weight 5 gives the two terms a similar size.

\subsection{Feedback and refinement}
\label{sec:loop}
The designer receives an initial brief describing the task, input format, evaluation score, constraints, experiment interface, and a catalog of the practice clips. In each round, the designer generates a complete version of the program and, when a simulator is available, proposes up to 20 experiments. The lab evaluates the program, executes the proposed experiments, and provides four types of feedback: (i) cross-validated prediction scores compared with the benchmark's reference model; (ii) prediction errors across different tasks and motion types (carried, hinged, or other); (iii) detailed descriptions of the 15 clips with the largest prediction errors, including visual comparisons between predicted and ground-truth motion for the worst cases; and (iv) comparisons between the predicted and observed outcomes of the proposed experiments.

This feedback allows the designer to identify prediction failures and refine the program without explicit guidance on which rules to implement. Before generating the next version, the designer may also perform up to four diagnostic \emph{probes}: debugging code that the sandbox runs on practice clips of its choice to examine the program's behavior. In addition, the designer keeps a notebook, which the lab returns every round, allowing it to retain its observations and insights throughout the refinement process.


\subsection{Experiment-driven discovery}
\label{sec:lab}
A world model must predict the outcomes of action plans that the robot has not executed, yet recordings provide information only about previously executed plans. \new{For instance, recordings of a robot carrying a cup never show where the cup falls if the gripper opens halfway.} When a simulator of the recorded scenes is available, as in BEHAVIOR-1K, the designer can therefore perform physical interventions. Each experiment specifies a practice clip and a modification to its recorded action plan: from step $k$, a gripper opens or closes; an arm, the base, or the entire robot remains stationary; the plan is executed at $0.5$--$2\times$ its original speed; or an object is displaced. The lab restores the exact initial state of the clip in OmniGibson~\cite{li2024behavior} and executes both the original and modified plans within the same session. Each scene point belongs to a simulator mesh $o$, with rigid motion $D^{o}_{t}$ from step 0 to step $t$. The experimental outcome is then \emph{anchored to the recording}:
\begin{equation}
x^{\text{exp}}_t \;=\; D^{o,\text{edit}}_{t}\,\big(D^{o,\text{replay}}_{t}\big)^{-1}\,x^{\text{rec}}_t .
\label{eq:anchor}
\end{equation}
The simulator therefore contributes only the changes induced by the intervention, while an unmodified plan reproduces the original recording exactly. The program, trained without the fold containing the corresponding clip, predicts each experimental outcome before it is revealed. The outcome is subsequently incorporated into the practice data. \new{The program thus also learns from plans that were never recorded, which helps it generalize to new plans, such as a gripper that releases an object; \cref{sec:discovery} tests this on edited plans.} How the lab calibrates the simulator's replays, and on which clips experiments are allowed, is described in \cref{sec:lab_supp}.

\subsection{Freezing and standalone testing}
\label{sec:freeze}
\new{At the end of practice, the version $\pi^\star$ with the lowest cross-validated score is frozen: its code is fixed
by its hash and never changed again. \learn then runs once on all practice data, and the resulting state is stored,
$\theta^\star=\learn_{\pi^\star}(\mathcal{D})$. At test time only \predict runs, $\hat P=\predict_{\pi^\star}(\theta^\star,x)$:
it receives the input $x$ of a test clip and nothing else --- no LLM, no simulator and no scene structure ---
and runs on a CPU. Test episodes are never used in practice, each frozen program runs once per test set, and no test
result is shown to the designer. The result is a standalone world model: a program that can be read, checked and run
on any computer with NumPy and SciPy.}

\section{Experiments}
\label{sec:exp}

\begin{table*}[t]
\centering
\footnotesize
\setlength{\tabcolsep}{4.5pt}
\caption{\textbf{BEHAVIOR-1K, scored with \pw's protocol.} \Tset: 221 clips with moving points across 36 tasks from episodes absent from both \pw's released data and ours. Frozen programs were evaluated once, without model selection. $\Delta$: paired difference to \pw with task-clustered 95\% confidence intervals; ${<}$0.1 and ${>}$5\cm: percentages of clips below and above these thresholds; Won: percentage with lower moving error than \pw. All methods receive identical clips, scene points, and planned robot motion. Rule-based radii are selected on practice clips; the ``privileged'' variant also receives simulator object labels.}
\label{tab:main}
\begin{tabular}{@{}l c c c ccc c@{}}
\toprule
 & \multicolumn{2}{c}{Moving error (cm)} & All-point & \multicolumn{3}{c}{Per-clip moving error} & \\
\cmidrule(lr){2-3} \cmidrule(lr){5-7}
Method & Mean & $\Delta$ to \pw [95\% CI] & error (cm) & Median (cm) & ${<}$0.1\cm & ${>}$5\cm & Won \\
\midrule
Static (no motion) & 13.88 & +11.75 [+9.83, +13.47] & 0.480 & 10.06 & 0\% & 76\% & 3\% \\
Gripper rule ($r=30$\cm) & 3.341 & +1.21 [+0.58, +1.98] & 0.396 & 0.050 & 53\% & 19\% & 68\% \\
\quad whole objects ($r=8$\cm, privileged) & 2.670 & +0.54 [$-$0.03, +1.21] & 0.211 & 0.013 & 59\% & 14\% & 73\% \\
\pw & 2.128 & -- & 0.214 & 0.79 & 0\% & \textbf{8\%} & -- \\
\ourrow \method  & \textbf{1.918} & $-$0.21 [$-$0.52, +0.15] & \textbf{0.155} & \textbf{0.009} & \textbf{66\%} & 10\% & \textbf{81\%} \\
\bottomrule
\end{tabular}

\vspace{-0.6em}
\end{table*}

\begin{table*}[t]
\centering
\footnotesize
\setlength{\tabcolsep}{4.5pt}
\caption{\textbf{RoboTwin, scored with \unitas's protocol} (\Tset: 335 moving clips, 50 tasks; 550 episodes held out by \unitas's released code). Points moving more than 1\cm from their initial position within 20 frames count as moving. Errors are averaged over frames 4, 8, 12, 16 and 20, then within and across task--scene groups. \method ran once on these clips. $\Delta$: paired difference to \unitas with a task-clustered 95\% interval; Won: percentage of clips with lower moving error. All methods receive identical clips, points and recorded gripper motion.
$^{\dagger}$\new{Reported by \unitas~\cite{wang2026unitas} on different test clips (unpaired): \unitas reports 0.427, 0.043, 0.825 and 92.3 there, versus 0.548, 0.059, 0.949 and 88.5 here. DA3: Depth Anything~3~\cite{lin2025depthanything3}; STv2: SpatialTrackerV2~\cite{xiao2025spatialtrackerv2}, used to lift predicted videos to 3D.}}
\label{tab:robotwin}
\begin{tabular}{@{}l c c c c c c@{}}
\toprule
 & \multicolumn{2}{c}{Moving ADE (cm)} & Static ADE & Moving FDE & Acc@1\cm & \\
\cmidrule(lr){2-3}
Method & Mean & $\Delta$ to \unitas [95\% CI] & (cm) & (cm) & (\%) & Won \\
\midrule
Ctrl-World~\cite{guo2025ctrlworld} + DA3 + STv2$^{\dagger}$ & 3.310 & -- & 0.369 & 5.503 & 41.5 & -- \\
X-WAM~\cite{guo2026xwam} + STv2$^{\dagger}$ & 2.286 & -- & 0.122 & 3.886 & 49.7 & -- \\
\pw{}$^{\dagger}$ & 0.656 & -- & 0.084 & 1.050 & 88.2 & -- \\
\midrule
Static (no motion) & 3.796 & +3.25 [+2.45, +4.06] & \textbf{0.002} & 6.333 & 33.2 & 2\% \\
\unitas (recorded gripper motion) & 0.548 & -- & 0.059 & 0.949 & 88.5 & -- \\
\ourrow \method & \textbf{0.411} & $-$0.14 [$-$0.24, $-$0.01] & 0.003 & \textbf{0.552} & \textbf{90.4} & \textbf{82\%} \\
\bottomrule
\end{tabular}

\vspace{-0.6em}
\end{table*}

\new{We evaluate \method on two benchmarks, each against a recent neural world model trained on far more data.
The experimental setup --- the benchmarks, the test sets of new episodes (\Tset), the development
sets (\D{1}--\D{7}), the baselines and the statistics --- is given in the supplementary material (\cref{sec:setup}). \Cref{sec:main} compares the frozen program with \pw on
BEHAVIOR-1K, and \cref{sec:robotwin} with \unitas on RoboTwin. \Cref{sec:reading} analyses the errors and shows forecasts.
\Cref{sec:ablation} presents ablation studies, and \cref{sec:size} reports size, speed and cost.
In addition, \cref{sec:hiddenexp} shows that the same practice extends to other simulators: with a radio simulator of 60\,GHz and ultra-wideband radar in the robot's palms, the \llm wrote a module that estimates the hidden weight of a closed container and thus forecasts whether the robot can lift it.}

\begin{figure*}[t]
\centering
\includegraphics[width=\textwidth]{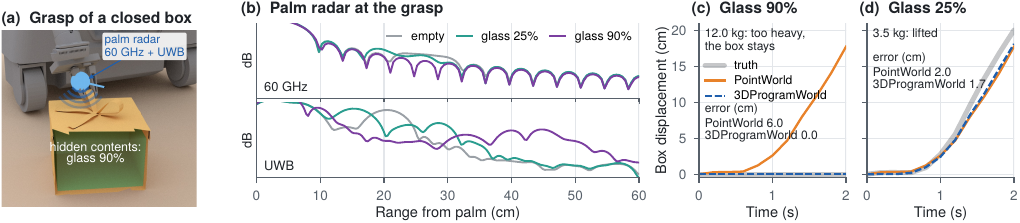}
\vspace{-1.5em}
\caption{\new{\textbf{Hidden contents: one test event} (a closed gift box with three different contents). (a) The grasp in
the simulator's renderer, with the box's front wall cut away to show the hidden contents, drawn as the block of
glass that the simulation uses, filling 90\% of the box's inner height (the cameras see only
the closed box); at the grasp, the radar in the holding palm takes a single reading, and the robot adds no motion for
sensing. (b) Range profiles of
the palm's 60\,GHz and ultra-wideband radar for the three contents of the same box. (c, d) Displacement of the box's centroid over
the 2\,s clip. The 12.0\,kg content exceeds the 5\,kg payload, so the box stays in place: the module keeps it in place,
whereas \pw forecasts the planned lift. Numbers: container error.}}
\label{fig:hidden}
\vspace{-0.6em}
\end{figure*}


\subsection{\texorpdfstring{\new{Comparison with \pw on BEHAVIOR-1K}}{Comparison with PointWorld on BEHAVIOR-1K}}
\label{sec:main}
\textbf{\new{Main results}} (\cref{tab:main}). \new{An \emph{episode} is a complete recording of the robot performing a task from start to finish, whereas a \emph{clip} is a short temporal window extracted from an episode (2\,s on BEHAVIOR-1K; \cref{sec:program}). Thus, clips from the same episode share the same scene and objects.} \new{The episodes in \Tset are absent from both our data and \pw's released data. Therefore, \cref{tab:main} evaluates how well each model generalizes to new episodes. By contrast, for the benchmark's released test clips, \pw has seen other segments of the same episodes (\cref{sec:newtest}). However, the tasks remain the same: both models learned from episodes of these tasks, and \pw was trained on all of them. 
A hand-written gripper rule, which moves all points within 30\cm of the gripper with it while the gripper is closed (\cref{sec:setup}), achieves near-exact predictions on 53\% of the clips but yields a mean error of 3.34\cm; a privileged variant that moves whole objects using the simulator's object labels still yields 2.67\cm. \pw achieves a mean error of 2.13\cm and a median error of 0.79\cm, with no clip exhibiting an error below 0.1\cm.} The frozen program achieves the lowest mean moving error of 1.92\cm, representing a 10\% reduction relative to \pw (the confidence interval $[-0.52, +0.15]$ includes zero), and a 28\% lower all-point error (0.155 versus 0.214\cm). \new{The program achieves near-exact predictions on 66\% of the clips, with a median error of 0.009\cm, and outperforms \pw on 81\% of the clips.} The program learned from 853 clips and 24{,}394 library cases, whereas \pw was trained on approximately two million trajectories. \new{Each program reported in \cref{tab:main} was evaluated once on \Tset.}

\subsection{\texorpdfstring{\new{Comparison with \unitas on RoboTwin}}{Comparison with UNITAS on RoboTwin}}
\label{sec:robotwin}


\textbf{\new{Main results}} (\cref{tab:robotwin}). \new{\Tset contains the 550 episodes held out by \unitas's released trainer. None of these episodes appears in our practice, library, or validation data; therefore, \cref{tab:robotwin} also evaluates generalization to new episodes. Although \unitas does not specify its training episodes, it does not perform better on episodes known to have been included in its training data; thus, any overlap would favor \unitas (\cref{sec:robotwin_supp}). Predicting no motion yields a mean error of 3.80\cm, whereas \unitas achieves 0.548\cm.} \new{\method} reduces \unitas's moving error by 25\% ($-$0.14\cm, $[-0.24, -0.01]$), static error by 95\% \new{(0.003 versus 0.059\cm)}, and final-frame error by 42\% \new{(0.552 versus 0.949\cm). It also achieves a higher Acc@1\cm (90.4 versus 88.5\%)} and a lower error on 82\% of the clips \new{(median errors of 0.131 versus 0.472\cm)}, while learning from approximately 1{,}900 episodes compared with \unitas's 27{,}000, without using any images. \new{\method was evaluated once on \Tset. It was evaluated despite achieving only comparable validation accuracy to \unitas (1.057 versus 1.053\cm), a deviation documented in \cref{sec:robotwin_supp}.}


\begin{table}[t]
\centering
\footnotesize
\setlength{\tabcolsep}{2.2pt}
\caption{\new{\textbf{Hidden contents} (315 test lifts across 35 unseen events). Point cloud only: the frozen program (\cref{tab:main}). Module: its extension with or without radar. Too-heavy: 74 containers exceeding the 5\,kg payload limit; Found: correctly identified cases. $\Delta$: difference relative to \pw with task-clustered 95\% confidence intervals.}}
\label{tab:hidden}
\begin{tabular}{@{}l c c c c@{}}
\toprule
 & \multicolumn{2}{c}{Container error (cm)} & \multicolumn{2}{c}{Too-heavy lifts} \\
\cmidrule(lr){2-3} \cmidrule(l){4-5}
Method & Mean & $\Delta$ [95\% CI] & Error & Found \\
\midrule
\pw & 3.508 & -- & 7.27 & -- \\
Point cloud only & 3.530 & +0.02 [$-$0.28, +0.31] & 7.54 & 0/74 \\
Module, no radar & \ptwo{3.048} & \ptwo{$-$0.46 [$-$0.91, $-$0.13]} & \ptwo{5.52} & 0/74 \\
\ourrow Module, radar & \ptwo{\textbf{2.797}} & \ptwo{$-$0.71 [$-$1.22, $-$0.26]} & \ptwo{\textbf{3.79}} & \ptwo{\textbf{20/74}} \\
\bottomrule
\end{tabular}

\vspace{-0.6em}
\end{table}

\subsection{\texorpdfstring{\new{Forecasting with Hidden Physical Properties}}{Forecasting with Hidden Physical Properties}}
\label{sec:hiddenexp}

\new{A world model that predicts dynamics from a camera point cloud cannot observe the interior of closed containers, although their hidden contents may determine the outcome of an action plan. We re-simulate BEHAVIOR-1K lifting trajectories involving closed containers (boxes, bins, coolers, and others across eight tasks) with hidden contents of known material and mass. We impose a payload limit of 5\,kg, such that containers exceeding this limit remain stationary, whereas lighter containers are lifted by the compliant arm, which sags more under heavier loads. Consequently, identical point clouds and action plans can lead to different physical outcomes. We evaluate prediction accuracy using the \emph{container error}, defined as the moving error computed over the container's points.}

\new{Each palm of the robot is equipped with two radar chips: a 60\,GHz FMCW radar and an ultra-wideband radar (3.5--9.5\,GHz). The sensors acquire a single reading when the robot grasps the container, without requiring additional motion for sensing (the radar readings are simulated using ray tracing\ptwo{ on the single frame at which the hand closes}; \ptwo{\cref{sec:hidden,sec:radiosim}}). Following the same practice procedure as for the main program, the \llm generates a hidden-contents module (\ptwo{1{,}037} lines of code over 8 rounds, costing \ptwo{\$12}). The module refines the frozen program's prediction in three steps. (1)~\emph{Weight}: the module first identifies the points belonging to the container using a random forest implemented within the generated code. It then estimates the total weight \ptwo{as an even mix of two routes: a direct estimate, and the empty container's weight plus the product of its internal volume and the density of its contents, the latter inferred from the radar signals}. The typical dimensions, wall thickness, and empty weight of each container type are stored in a small lookup table constructed from the practice containers, with the appropriate entry selected according to the robot's task. (2)~\emph{Decision}: if the container is likely to exceed 5\,kg, it is predicted to remain stationary; if it is likely to be lighter, it is predicted to be lifted. In uncertain cases, the module predicts partial motion. (3)~\emph{Motion}: for a lifted container, the module adjusts the frozen program's prediction to account for the sag of the compliant arm under the estimated weight. The module receives no segmentation labels. The practice dataset comprises 726 lifts across 66 events, while the validation (18 events) and test (35 events) sets are split at the episode level. The frozen module is evaluated once on the validation set, where it outperforms \pw (\ptwo{5.67} versus 6.39\cm), and subsequently once on the test set.}

\begin{figure*}[t]
\centering
\resizebox{\textwidth}{!}{%
\begin{tikzpicture}[x=1pt,y=1pt]
\node[inner sep=0pt,anchor=south west] at (0,0) {\includegraphics{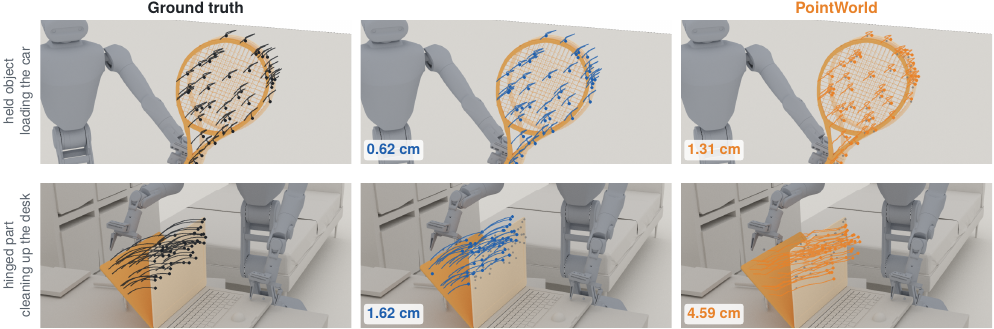}};
\fill[white] (209,148.6) rectangle (288,157.71);
\node[anchor=base,inner sep=0pt,text=cOurs] at (247.78,151.11)
  {\fontfamily{phv}\bfseries\fontsize{7.5}{7.5}\selectfont 3DProgramWorld (ours)};
\end{tikzpicture}}
\vspace{-1.5em}
\caption{\new{\textbf{Forecasts of 2\,s of motion on two additional test clips} (unseen episodes), rendered from restored simulator states. Lighter colors indicate ground-truth positions after 2\,s. Trajectories of the same sampled moving points are shown for ground truth (left), \method (middle), and \pw (right). Grey dots indicate ground-truth endpoints; numbers denote per-clip moving errors.}}
\label{fig:qual2}
\vspace{-0.6em}
\end{figure*}

\textbf{\new{Main results}} \new{(\cref{tab:hidden}, \cref{fig:hidden}). From the point cloud alone, neither the
frozen program nor \pw can see inside the container (3.53 and 3.51\cm). With radar, the module lowers \pw's container
error by \ptwo{20\% (2.80\cm, $[-1.22, -0.26]$)}, mainly on too-heavy lifts (\ptwo{3.79} against 7.27\cm); without radar, it
reaches only \ptwo{3.05\cm} \ptwo{and never calls a container too heavy (0 of 74, against 20 with radar),
so what it gains without the readings comes from a better motion model rather than from sensing (5.52 against
3.79\cm on those lifts)}. In \cref{fig:hidden}, the palm radar reads the closed box once at the grasp (a); its profiles
differ with the contents (b); for the 12.0\,kg content, the module keeps the box in place, whereas \pw forecasts the
lift (c), and for the 3.5\,kg content both forecast the lift (d).}

\new{The sensors are simulated, and the payload limit is a rule we impose. Real radar chips
also leak strongly within the first centimetres, which the simulation does not model; blanking every profile below
5\cm in practice and test leaves the result unchanged (\ptwo{2.83}\cm). \ptwo{The test set is small (35 events).}}

\subsection{\texorpdfstring{\new{Analysis and qualitative results}}{Analysis and qualitative results}}
\label{sec:reading}


\new{\Cref{fig:teaser,fig:qual2} illustrate the frozen program's predictions on test clips from unseen episodes. Near-exact predictions are common: the program achieves an error below 0.1\cm on 146 of the 221 clips in \Tset, whereas \pw produces approximate predictions on every clip (median error of 0.79\cm). In \cref{fig:qual2}, the program's predicted trajectories closely match the ground-truth trajectories for a carried racket (top; 0.62 versus 1.31\cm) and a laptop screen rotating about its hinge (bottom; 1.62 versus 4.59\cm), whereas \pw's predicted endpoints deviate further from the ground truth. Across all clips of each motion type, the program halves \pw's prediction error for carried objects, whereas \pw performs better on hinged parts and objects undergoing pushing, tipping, or falling. The program's errors are concentrated in a small number of failure cases arising from incorrect scene interpretations: the 22 clips with errors exceeding 5\cm (10\%) account for 79\% of its mean error. These failure cases, additional qualitative results, and a detailed analysis are presented in the supplementary material (\cref{sec:analysis_supp,sec:failures_supp}).} \alignadd{The two error distributions therefore differ in shape, not only in mean: ours are near zero on most clips and large on a few, whereas \pw's are moderate almost everywhere. The mean alone hides this, which is why \cref{tab:baselines} also reports the share of clips below 0.1\cm.}

\begin{table}[t]
\centering
\footnotesize
\setlength{\tabcolsep}{2.6pt}
\caption{\textbf{Designer and learner} on \Tset. \emph{Designer only}: no data-driven learning. \emph{Learner only}: no LLM. Moving error (cm); $\Delta$: paired difference to \pw; ${<}$0.1: percentage of clips below 0.1\cm.}
\label{tab:baselines}
\begin{tabular}{@{}l c c c@{}}
\toprule
Method (data for \learn) & Moving & $\Delta$ to \pw & ${<}$0.1 \\
\midrule
\pw (${\sim}$2\,M traj.) & 2.13 & -- & 0\% \\
\midrule
\multicolumn{4}{@{}l}{\textit{Designer only}} \\
\quad stage-1 setup, 3 runs (none) & 2.37 & $+$0.24 & 65\% \\
\multicolumn{4}{@{}l}{\textit{Learner only}} \\
\quad nearest clip (853 clips) & 4.92 & $+$2.79 & 39\% \\
\quad point network (853 clips) & 9.35 & $+$7.23 & 0\% \\
\midrule
\multicolumn{4}{@{}l}{\textit{Designer and learner (\method)}} \\
\quad stage 1, 3 runs (169 clips) & 2.02 & $-$0.11 & 68\% \\
\ourrow \quad final (853 clips + library) & \textbf{1.92} & $-$0.21 & \textbf{66\%} \\
\bottomrule
\end{tabular}
\vspace{-1.8em}
\end{table}

\begin{figure*}[t]
\centering
\begin{minipage}[t]{0.485\textwidth}
\centering
\includegraphics[width=\linewidth]{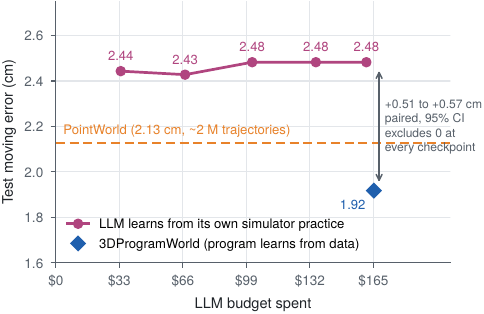}
\vspace{-1.8em}
\caption{\textbf{Same budget, the \llm as the learner}: 221 test clips, programs frozen at each fifth of the budget.}
\label{fig:budget}
\end{minipage}\hfill
\begin{minipage}[t]{0.485\textwidth}
\centering
\includegraphics[width=\linewidth]{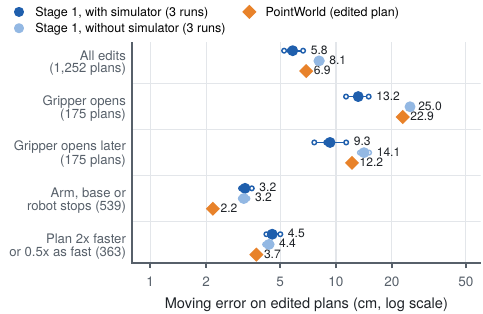}
\vspace{-1.8em}
\caption{\textbf{What-if test}: 1{,}252 edited plans of 182 clips, dots: the three stage-1 runs of each arm.}
\label{fig:whatif}
\end{minipage}
\vspace{-0.6em}
\end{figure*}

\subsection{\texorpdfstring{\new{Ablation studies}}{Ablation studies}}
\label{sec:ablation}
\new{We change one part of \method at a time; all ablations with their full results, and the practice stages, are
in \cref{sec:ablation_supp}.}

\label{sec:learning}
\textbf{Designer and learner.} \Cref{tab:baselines} evaluates the contribution of each role by removing one at a time. The \emph{designer-only} setting repeats stage~1 using the same clips, rounds, and feedback, but \learn receives no data. Consequently, all constants must be specified directly by the \llm, following the conventional setting of prior programmatic world models (\cref{sec:related}). The \emph{learner-only} setting removes the LLM and considers two baselines: a nearest-clip learner that transfers motion from the most similar practice clip, and a point network trained on the same clips to predict individual point displacements, as \pw does. Without the designer, both learners struggle to exploit the available data: the nearest-clip learner achieves an error of 4.92\cm, 2.6 times that of our program, while the point network achieves 9.35\cm, approaching the error of predicting no motion (13.88\cm). Without the learner, the \llm must specify the constants directly, resulting in lower prediction accuracy: its programs achieve an error of 2.37\cm on \Tset compared with 2.02\cm for stage~1 ($[-0.18, +0.91]$), and exhibit 12\% higher error on four development sets (2{,}874 clips; $[+0.04, +0.25]$\cm). \new{Conversely, retraining the final program with its code fixed on 10\%, 25\%, and 50\% of its data gives 1.44, 0.92, and 0.90\cm on the same development sets, against 0.79\cm with all of it. Without data, the program predicts no motion. The \llm therefore generates a program that learns from data, not a fixed set of rules.}

\textbf{\new{The LLM as the learner under the same budget.}} \new{In \cref{fig:budget}, the \llm is allocated the total budget of all seven practice stages (\$165) and learns directly from experimental outcomes, as in prior code world models. The \learn function receives no data. The programs are frozen and evaluated once after every 20\% of the budget is spent. Their prediction errors remain between 2.43 and 2.48\cm, exceeding those of \method by 0.51--0.57\cm (all paired confidence intervals exclude zero) and showing no improvement over \pw. With only the stage~1 budget, \method already achieves 2.02\cm against 2.44\cm.}

\label{sec:discovery}

\textbf{\new{Experiments on edited plans.}} \new{To isolate the contribution of physical experimentation, we compare three stage-1 runs developed with the simulator lab against three developed without it, using identical clips, rounds, and feedback. We evaluate the programs on two what-if tests comprising 319 and 1{,}252 edited action plans, respectively (\cref{fig:whatif}), with \pw receiving the same plans. \newgt{The test clips are excluded from practice, and their edits are predefined by the experimental protocol rather than selected by the \llm. The evaluation therefore measures generalization to new scenes and objects under familiar types of intervention.} Programs developed with experiments achieve lower moving errors than those developed without them --- 6.66 versus 10.90\cm ($-$39\%, $[-5.34, -3.05]$) and 5.85 versus 8.11\cm ($-$28\%, $[-2.94, -1.66]$) --- and outperform \pw (9.75 and 6.92\cm). The improvement primarily arises from predicting the motion of released objects, whereas \pw performs better when the robot stops or slows down. On recorded plans, both settings achieve comparable errors (1.12 versus 1.13\cm, $[-0.08, +0.07]$). Physical experimentation therefore teaches dynamics absent from the recorded trajectories.}

\subsection{\texorpdfstring{\new{Size, speed, and cost}}{Size, speed, and cost}}
\label{sec:size}
\new{The program comprises 5{,}963 lines of code and a 67\,MB learned state on disk. It forecasts one clip per CPU
core: a single clip \ptwo{--- 11 steps of 12{,}000 points, forecast once per action ---} takes 2.0\,s and 0.8\,GB of RAM, against 12.0\,s for \pw with two threads on the same CPU, or 3.4\,s with 16.
Having no batch, it instead runs 16 clips in 16 processes\ptwo{, matching \pw's batch of 16}, one forecast every 0.18\,s using 5.3\,GB of RAM in total;
\pw (1.29 billion parameters) runs 16 clips in one batch on a GPU at 0.030\,s per clip, but needs 24.8\,GB of GPU
memory. GPU acceleration of the decision forests provides a 1.6-fold speedup with identical predictions. The total
practice cost using the \llm was \$165 on BEHAVIOR-1K (45 rounds, 481 experiments) and \$106 on RoboTwin (43 rounds).
Inference requires neither an LLM, a neural network, nor a GPU.}

\section{Conclusion}
\label{sec:limits}

LLMs can generate standalone world models for dense 3D dynamics with their own learning algorithms. Learning outside the LLM's context decouples data from its cost, while simulator experiments improve forecasts under unobserved action plans. The program achieves lower mean error than \pw on BEHAVIOR-1K and lower moving-point error than \unitas on RoboTwin using less data, with CPU inference requiring no LLM, neural network, or GPU.

\bibliography{main}
\bibliographystyle{icml2026}

\newpage
\appendix
\onecolumn
\DeclareRobustCommand{\supprevision}[1]{#1}
\newcommand{\suppcheck}[1]{\supprevision{\textit{[Author check: #1]}}}
\DeclareRobustCommand{\suppfix}[1]{#1}

\begin{center}
{\large\bfseries Supplementary Material}
\end{center}

\noindent \supprevision{This supplementary material comprises seven sections. \Cref{sec:alg} presents the algorithmic overview, \cref{sec:setup_part} the experimental setup and \cref{sec:exp_part} the additional experiments. \Cref{sec:analysis_part,sec:vis_part} provide detailed analyses, failure cases, per-task results and additional qualitative examples. \Cref{sec:program_part} describes the practice stages and the lab, and \cref{sec:cost_part} reports the use of AI tools and the designer prompt.}

\section{\texorpdfstring{\supprevision{Algorithmic overview}}{Algorithmic overview}}
\label{sec:alg}
\begin{algorithm}[!ht]
\caption{\supprevision{\method. The tags \textbf{(1)}--\textbf{(5)} correspond to the five steps of \cref{fig:method}. The algorithm describes the practice loop within a stage and final freezing after practice. \textsc{Designer} is the \llm; the remaining computations are executed by the lab. The designer receives feedback $F$, diagnostic probe output $r$, and the brief and notebook, rather than the complete point data.}}
\label{alg:round}
\begin{algorithmic}[1]
\REQUIRE \supprevision{brief $b$; recorded clips $\mathcal D_{\rm rec}$, available experimental outcomes $\mathcal D_{\rm exp}$, and auxiliary learning data $\mathcal D_{\rm aux}$ (scene structure and case library, when available); a simulator, if available}
\STATE \supprevision{$H\gets\varnothing$;\; initialize $n,\pi^\ast$ (empty at the first stage)}
\STATE \supprevision{For a later stage, rescore the best earlier program on the current data}
\WHILE{a practice round remains}
  \STATE \textbf{(1)} $r\gets$ \textsc{Probe}$(\pi^\ast)$
         \hfill\textit{$\le4$ probes, run on practice clips the designer names}
  \STATE \textbf{(1)} $(\pi,\mathcal{E},n)\gets$ \textsc{Designer}$(b,H,r,n)$
         \hfill\textit{one whole program, $\le20$ experiments}
  \STATE \textbf{(2)} \supprevision{$S\gets$ \textsc{Score}$(\pi,\mathcal D_{\rm rec},\mathcal D_{\rm exp},\mathcal D_{\rm aux})$}
         \hfill\supprevision{\textit{5-fold by episode; score recorded clips only}}
  \IF{a simulator exists}
    \FOR{each experiment $e\in\mathcal{E}$}
      \STATE \textbf{(4)} \supprevision{$\hat y_e\gets\predict_\pi(\learn_\pi(\mathcal D_{\neg f(e)}),x_e)$}
             \hfill\textit{forecast first}
      \STATE \textbf{(4)} $y_e\gets$ \textsc{Run}$(e)$, anchored (\cref{eq:anchor})
             \hfill\supprevision{\textit{experimental outcome}}
      \STATE \textbf{(4)} \supprevision{$\mathcal D_{\rm exp}\gets\mathcal D_{\rm exp}\cup\{(x_e,y_e)\}$}
             \hfill\textit{\learn may use it from now on}
    \ENDFOR
  \ENDIF
  \STATE \textbf{(3)} $F\gets$ \textsc{Feedback}$(S$, reference score, errors by task and motion, 15 worst clips,
         $\{(\hat y_e,y_e)\}$, $n)$
  \STATE \phantom{\textbf{(3)}} \supprevision{$H\gets H\cup\{(\pi,S,F)\}$;\; update $\pi^\ast$ if $S$ improves the stage's best score}
\ENDWHILE
\STATE \textbf{(5)} \supprevision{After the final stage, $\theta^\ast\gets\learn_{\pi^\ast}(\mathcal D_{\rm rec},\mathcal D_{\rm exp},\mathcal D_{\rm aux})$; freeze $\pi^\ast,\theta^\ast$}
\STATE \phantom{\textbf{(5)}} \supprevision{$\hat P\gets\predict_{\pi^\ast}(\theta^\ast,x)$ for a new input $x$}
       \hfill\textit{test: a CPU, no LLM}
\end{algorithmic}
\end{algorithm}

\noindent\supprevision{In each cross-validation fold, learning excludes recorded clips and experimental outcomes derived from the held-out episodes, along with their associated scene structure; the disjoint case library may be used for learning. The score $S=\overline{E}_{\mathrm{moving}}+5\overline{E}_{\mathrm{all}}$ is computed on held-out recorded clips. Here, $\mathcal D_{\neg f(e)}$ denotes the learning data after excluding the fold containing experiment $e$'s source episode. The stage schedule and rescoring procedure are described in \cref{sec:curves}.}

\section{Experimental setup}
\label{sec:setup_part}
\supprevision{This section describes the benchmarks, data splits, model selection, and evaluation protocols.}

\subsection{\texorpdfstring{\new{Benchmarks, practice and scoring}}{Benchmarks, practice and scoring}}
\label{sec:setup}

\supprevision{\textbf{Benchmarks.} We evaluate two benchmarks (\cref{tab:setup}): \pw's BEHAVIOR-1K benchmark~\cite{huang2026pointworld,li2023behavior}, comprising 43 household tasks, and RoboTwin~2.0~\cite{robotwin2}, comprising 50 bimanual tabletop tasks in clean and randomised scenes, evaluated using \unitas's protocol (\cref{sec:robotwin_supp}). For each benchmark, we adopt the clip construction, metric and aggregation protocol of the corresponding reference model. Practice, library, development and final test data are disjoint at the episode level. The BEHAVIOR-1K development sets may share episodes with one another, as detailed in \cref{sec:dev}.}

\supprevision{\textbf{Practice and model selection.} Practice proceeds in stages, each initialized from the best program obtained so far. The authors determine the stage schedule, including changes to the practice data and the introduction of failure-focused feedback, diagnostic probes, case memory, scene structure and a recorded case library (\cref{sec:curves,sec:robotwin_supp}). The \llm generates every program. Stage selection uses only development data: \D{1}--\D{6} on BEHAVIOR-1K and 500 validation episodes on RoboTwin. \D{7} is not used for model selection (\cref{sec:dev}). No simulator interventions are performed on RoboTwin.}

\supprevision{\textbf{Test on new episodes.} On BEHAVIOR-1K, \Tset comprises \suppfix{demonstrations of the 2025 BEHAVIOR Challenge}~\cite{behavior2025challenge} absent from \pw's released data and all our other sets. We convert them using \pw's official extractor according to a protocol specified before conversion (\cref{sec:newtest}). On RoboTwin, \Tset comprises the 550 episodes held out by \unitas's released trainer. Each reported program is frozen before evaluation on \Tset; the RoboTwin protocol and its deviations are documented in \cref{sec:robotwin_supp}.}

\supprevision{\textbf{Comparison protocol.} The models are evaluated on the same clips using the same benchmark-specific metrics, although their input modalities differ. On BEHAVIOR-1K, both receive inputs from \pw's official extractor, and our program additionally receives the task ID (\cref{sec:dev}). On RoboTwin, our program receives points, colours, normals, the planned motion of both arms and the task ID; \unitas additionally uses three RGB-D views, the language instruction and 20 frames of robot history. The practice score weight (5, \cref{sec:learnscore}) is fixed across both benchmarks.}

\supprevision{\textbf{Baselines and statistics.} We compare with the released models of \pw~\cite{huang2026pointworld}, which predicts dense point motion from a point cloud and a robot action plan, and \unitas~\cite{wang2026unitas}, a 3D world-action model that predicts robot actions and the corresponding point displacements. \unitas is conditioned on the recorded gripper motion, following its scene-prediction evaluation protocol. \textbf{Static} predicts no motion. The \textbf{gripper rule} (BEHAVIOR-1K) moves points within $r$ of a gripper with its planned motion while it is commanded closed ($r=30$\cm, selected on practice clips); a privileged variant uses the simulator's object labels to move whole objects. The baselines in \cref{sec:learning} assess the contributions of the designer and learner. We report benchmark-specific mean errors, paired differences with task-clustered 95\% bootstrap confidence intervals, medians, and the proportion of clips on which our program achieves a lower error.}

\begin{table}[!ht]
\centering
\footnotesize
\setlength{\tabcolsep}{3pt}
\caption{\supprevision{\textbf{The two benchmarks.} Practice, library, development and final test data are disjoint by episode; individual development sets may share episodes. Ep.: episodes; traj.: trajectories. Details: \cref{sec:newtest,sec:dev,sec:curves,sec:robotwin_supp}.}}
\label{tab:setup}
\begin{tabular}{@{}lll@{}}
\toprule
 & BEHAVIOR-1K & RoboTwin 2.0 \\
\midrule
Tasks; clip length & 43; 2\,s & 50; 1.2\,s \\
Practice & 853 clips (172 ep.) & 500 ep. \\
Recorded library & 24{,}394 cases & 3{,}340 clips \\
Model selection & \D{1}--\D{6} & 500 val.\ ep. \\
\Tset (new ep.) & 226 clips, 36 tasks & 550 clips, 50 tasks \\
Stages; rounds; cost & 7; 45; \$165 & 4; 43; \$106 \\
Sim.\ experiments & 481 & none \\
Compared with & \pw (2\,M traj.) & \unitas (27\,k ep.) \\
\bottomrule
\end{tabular}
\vspace{-0.6em}
\end{table}

\subsection{Test set of new episodes}
\label{sec:newtest}
\paragraph{\texorpdfstring{\supprevision{Motivation for the independent test set.}}{Motivation for the independent test set.}} We chose the practice stages by their scores on \D{1}--\D{6}, and \D{7} shares 791 of
its 793 episodes with those sets. \pw's training data contain other moments of the same episodes. \Tset therefore
uses episodes that appear neither in our sets nor in \pw's release.

\paragraph{\texorpdfstring{\supprevision{Predefined protocol.}}{Predefined protocol.}} The rules below were fixed before a single episode was converted. We amended them
twice, both times before any result existed: the image settings of the next paragraph, and converting candidate
windows two at a time instead of one, which we checked picks the same clip for the first 19 accepted episodes.

\paragraph{\texorpdfstring{\supprevision{Clip construction.}}{Clip construction.}}
\begin{itemize}[leftmargin=1.2em, itemsep=1pt, topsep=2pt]
\item \emph{Episodes.} The raw 2025 BEHAVIOR Challenge recordings of the benchmark's 43 tasks hold 843 episodes that
are not in \pw's release. Each task's episodes are taken in a seeded order.
\item \emph{No re-uploads.} 85 released episodes of 15 tasks are missing from the raw data. A new clip whose robot
pose matrix matched one of theirs would be a re-upload, and would be dropped. None was found.
\item \emph{Conversion.} \pw's official extractor, default options, OmniGibson 3.7.2, run only on the candidate
windows with 12 warm-up frames each. On released clips it reproduces the release to about 1\,mm. In 3 of 30 released
clips one object replays differently, which moves both methods' ground truth alike.
\item \emph{Which clip.} A candidate window starts every fifth step and may contain no object transition. The windows
are visited in a seeded order, and the clip is the first of the first 12 visited whose largest object-point
displacement reaches 2\cm. One clip per episode. \D{7} also required the clip to be in \pw's test list; here no
moment of these episodes was ever used for training, so every clip is eligible.
\item \emph{Scoring.} Inputs and evaluation are built as for \D{1}--\D{7}, with the same \pw checkpoint. The final
program ran first, then the three stage-1 programs once each, then the baselines with their practice radii.
\end{itemize}

\paragraph{\texorpdfstring{\supprevision{Dataset composition.}}{Dataset composition.}} The protocol fixed two conversion rounds, up to 10 and then up to 20 episodes per
task, in the same seeded order; \Tset is the second round and contains the first. Of the 763 episodes examined, 406
are stored several to a file, which the official extractor refuses, and 131 have no window that meets the rule. The
remaining 226 were accepted, so \Tset is 226 clips, 221 of them with moving points, from 36 of the 43 tasks.

\paragraph{\texorpdfstring{\supprevision{Excluded tasks.}}{Excluded tasks.}} One has no new episode, five have only multi-episode files, and one has
a single episode with no qualifying window. \supprevision{On \D{7}, the final program achieves a larger reduction in mean error relative to \pw on these seven tasks than on the other 34} ($-$0.14 against $-$0.01\cm). For the stage-1 programs
it is the other way round ($+$0.44 to $+$0.70 against $+$0.23 to $+$0.41\cm), which moves their gap over all 41 \D{7}
tasks by 0.02--0.06\cm.

\paragraph{\texorpdfstring{\supprevision{Effect of rendering noise.}}{Effect of rendering noise.}} At the official renderer settings our GPU produces noisier colour images than the
release's. Before converting any new episode we re-rendered 30 released practice clips to measure the cost: the noise
raises \pw's moving error by 4\%, the final program's by 14\% and a stage-1 program's by 38\%. \supprevision{In this rendering control, the increase in error is larger for our programs than for the reference model.}

\paragraph{Results} (\cref{tab:main}). With every task weighted equally, \method scores 2.09\cm and \pw 2.14
($[-0.50, +0.63]$). The three stage-1 programs, which practised on 169 clips, score 1.90 ($[-0.54, +0.14]$ against
\pw), 2.16 ($[-0.44, +0.67]$) and 2.01\cm ($[-0.54, +0.44]$): 2.02\cm on average against 2.13 for \pw, and each is
below \pw on 82--84\% of the clips. Both the final program and \pw make about twice their \D{7} errors here, 2.1 and
2.3 times, at a similar static error (13.88 against 12.84\cm). On the first conversion round alone, 172 clips with
moving points, the final program scored 2.33 against 2.41\cm for \pw.

\supprevision{The development sets and \Tset assess different forms of generalization. \pw's training data contain other temporal windows from the episodes represented in \D{1}--\D{7}, whereas the episodes in \Tset are absent from its released data and all of ours. The program achieves a lower mean moving error on both \D{7} (0.909 against 0.940\cm; $-$0.03, $[-0.23, +0.17]$; \cref{tab:dev}) and \Tset (1.918 against 2.128\cm; $-$0.21, $[-0.52, +0.15]$; \cref{tab:main}). Neither confidence interval excludes zero. Because the tasks may share furniture and objects across episodes, \Tset measures generalization to unseen episodes of known tasks, not necessarily to unseen object identities.}

\subsection{Development sets}
\label{sec:dev}
\begin{figure}[!ht]
\centering
\includegraphics[width=0.55\textwidth]{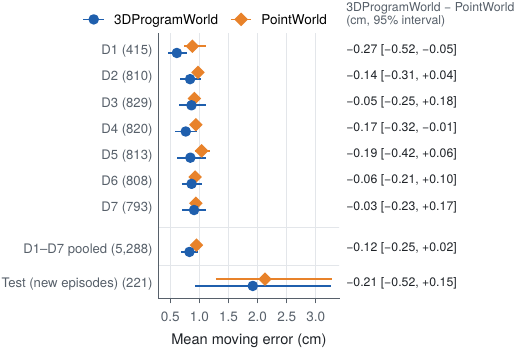}
\caption{\textbf{Development sets and \Tset}: mean moving error of \method and \pw with the paired difference and its
task-clustered 95\% interval.}
\label{fig:devsets}
\end{figure}

\Cref{tab:dev} gives the final program on the seven development sets: released test clips of \pw's benchmark, one clip
per episode with at least 2\cm of object motion, drawn with fixed seeds in the order listed.
\supprevision{\D{1}--\D{6} guided stage selection. \D{7} was drawn before the final stage from non-overlapping temporal windows; 791 of its 793 episodes nevertheless appear in earlier development sets. During stage evaluation, only the final and stage-6 programs were evaluated on \D{7}, including an ablation of the final program without the task ID.} On \D{7} the program is on
par with \pw on the moving-point error (0.909 against 0.940\cm, $[-0.23, +0.17]$) and has a 42\% lower all-point error
(0.081 against 0.141\cm, $[-0.082, -0.035]$), because it almost never moves points that stay still --- which a 1-cm
threshold on \pw's predicted displacement also achieves. It is below 0.1\cm on 66\% of the clips,
against one clip for \pw; its median is 0.020 against 0.69\cm, and it has the lower error on 79\% of the clips. It
exceeds 5\cm on 5.9\% of them (\pw: 0.8\%), and these few clips produce 53\% of its mean. Its moving error is lower than \pw's on all seven sets ($-$3\% to
$-$30\%; the intervals exclude zero on two; \cref{fig:devsets}).

\begin{table*}[!ht]
\centering
\footnotesize
\setlength{\tabcolsep}{3.2pt}
\caption{\supprevision{\textbf{Development sets}: released benchmark test clips from episodes held out of our practice and library data, in the order drawn.} \D{1}--\D{6} were
used to choose the stages; \D{7} was drawn before the last stage and used for no decision. Static: no point moves.
$\Delta$: paired difference of \method to \pw with a task-clustered 95\% interval. Won: share of clips on which \method
has the lower moving error. Median: per-clip moving error, \method\,/\,\pw.}
\label{tab:dev}
\resizebox{\textwidth}{!}{\begin{tabular}{@{}l cc >{\columncolor{cOursRow}}c c c >{\columncolor{cOursRow}}c c cc@{}}
\toprule
 & \multicolumn{4}{c}{Moving error (cm)} & \multicolumn{3}{c}{All-point error (cm)} & & \\
\cmidrule(lr){2-5} \cmidrule(lr){6-8}
Test set (clips) & Static & \pw & \method & $\Delta$ [95\% CI] & \pw & \method & $\Delta$ [95\% CI] & Won & Median \\
\midrule
\D{1} (415) & 13.43 & 0.879 & \textbf{0.612} & $-$0.27 [$-$0.52, $-$0.05] & 0.132 & \textbf{0.057} & $-$0.075 [$-$0.097, $-$0.051] & 82\% & 0.012\,/\,0.66 \\
\D{2} (810) & 13.30 & 0.975 & 0.840 & $-$0.14 [$-$0.31, +0.04] & 0.134 & \textbf{0.064} & $-$0.070 [$-$0.090, $-$0.047] & 78\% & 0.023\,/\,0.68 \\
\D{3} (829) & 12.93 & 0.915 & 0.864 & $-$0.05 [$-$0.25, +0.18] & 0.134 & \textbf{0.065} & $-$0.069 [$-$0.090, $-$0.045] & 79\% & 0.013\,/\,0.68 \\
\D{4} (820) & 12.79 & 0.940 & \textbf{0.765} & $-$0.17 [$-$0.32, $-$0.01] & 0.135 & \textbf{0.071} & $-$0.064 [$-$0.085, $-$0.037] & 80\% & 0.020\,/\,0.67 \\
\D{5} (813) & 14.00 & 1.038 & 0.844 & $-$0.19 [$-$0.42, +0.06] & 0.140 & \textbf{0.068} & $-$0.071 [$-$0.095, $-$0.041] & 81\% & 0.014\,/\,0.68 \\
\D{6} (808) & 12.88 & 0.927 & 0.866 & $-$0.06 [$-$0.21, +0.10] & 0.141 & \textbf{0.069} & $-$0.072 [$-$0.095, $-$0.046] & 78\% & 0.017\,/\,0.70 \\
\D{7} (793) & 12.84 & 0.940 & 0.909 & $-$0.03 [$-$0.23, +0.17] & 0.141 & \textbf{0.081} & $-$0.060 [$-$0.082, $-$0.035] & 79\% & 0.020\,/\,0.69 \\
\midrule
all sets (5{,}288) & 13.15 & 0.950 & 0.829 & $-$0.12 [$-$0.25, +0.02] & 0.137 & \textbf{0.069} & $-$0.068 [$-$0.083, $-$0.051] & 79\% & 0.017\,/\,0.68 \\
\bottomrule
\end{tabular}
}
\end{table*}

\section{\texorpdfstring{\supprevision{Additional experiments}}{Additional experiments}}
\label{sec:exp_part}
\supprevision{This section provides additional details on the hidden-contents and RoboTwin studies, the two edited-plan evaluations, and data scaling.}

\subsection{\texorpdfstring{\supprevision{Forecasting with hidden physical properties}}{Forecasting with hidden physical properties}}
\label{sec:hidden}
\supprevision{This experiment evaluates whether the generated world model can exploit additional sensory information to predict the dynamics of closed containers whose contents are unobservable in camera point clouds. The additional input consists of simulated palm-mounted radar readings acquired at grasp time.}

\supprevision{\textbf{Lifts with hidden mass.}} We re-simulate the BEHAVIOR lifts of closed containers (boxes, bins,
coolers and others; eight container tasks) with hidden contents of known material and mass. A payload rule makes the
outcome depend on the weight: the arm cannot lift a container heavier than 5\,kg, which then stays where it is, while a
lighter one is lifted \new{by the compliant arm, which sags more under heavier loads}. \suppfix{The \emph{container error} is the mean error over the container's points at steps 1--10, whether or not
they move, so a lift that the payload rule refuses is scored as well: a module that predicts motion there is
penalised. The stop rule and every reported container error use this quantity.}

\textbf{Sensors.} \supprevision{Sensing requires no additional robot motion.} At the grasp, the holding palm reads a 60\,GHz FMCW radar (60--64\,GHz,
4\,GHz bandwidth, range resolution 3.75\cm) and an ultra-wideband radar (3.5--9.5\,GHz); if the other hand is within
5\cm of the container, its palm reads too, and a palm-to-palm ultra-wideband link passes through the container. Each
reading is a range profile (the inverse Fourier transform of the band's response), \new{\suppfix{the two palm
radars} simulated by our own ray tracer on Mitsuba, the engine of Sionna RT~\cite{hoydis2023sionna}, over the real
meshes of the room, the robot and the container, with the contents as cuboids of their material and standard material
models~\cite{itu2040}\suppfix{; the palm-to-palm link is computed analytically from the same material models, with
diffraction around the container~\cite{itu526}, and uses no ray tracer}.} The sensors and the payload were fixed before the
runs reported here.

\textbf{Protocol.} \supprevision{The practice data comprise 66 lift events from practice episodes, each with 11 contents (726 lifts), a sensing library of 24 randomly generated contents per practice event, and the \llm's experiments. The validation and test sets comprise 18 and 35 lift events, respectively (315 test lifts), with episode-level splits and all container tasks represented in each set.} \suppfix{An experiment is a filling that the \llm designs --- a material and how full --- which the lab places in
a practice container, lifts, and returns as readings with the motion that followed.} The inputs contain no segmentation labels: the module finds the container
itself (the container mask is a learning target in practice only). \suppfix{At test the module receives the scene point
cloud with the robot's action plan and arm model, the frozen BEHAVIOR-1K program's forecast, the readings from the
grasp frame, and a per-kind table of typical container size, wall thickness and empty mass, built from the practice
containers and looked up by the robot's task; it receives no facts about the particular container in front of it. No
LLM runs at validation or test: the frozen module is an ordinary program and runs alone.} Stop rule: the module with the best practice score is
frozen and run once on validation; only if it beats \pw there is it run once on test.

\textbf{Module.} \supprevision{The module extends the frozen BEHAVIOR-1K world model. It receives the original scene forecast as input and updates only the predicted positions of the container points, leaving the other scene points unchanged.} \ptwo{The \llm practised 8 rounds (\$12.32); the version frozen by the practice score was that of round~4. The frozen
module (1{,}037 lines) finds the container with a random forest it implemented (24 trees over 44 features per point,
learned decision threshold 0.400), reads the inner volume off a one-time table of container kinds (6.39\,L inner of
7.25\,L outer for a gift box), extracts 481 features from the range profiles, and estimates the weight as an evenly
mixed pair of routes (a learned mixing weight of exactly 0.500): a 72-tree forest that predicts the mass directly, and
an 80-tree forest that predicts a 34-bin distribution over the content's density, which the inner volume turns into a
mass. A learned calibration then pulls both halfway towards a per-task prior. A soft gate on the probability of being
too heavy (threshold 0.450, width 0.100, both learned) decides how far the container moves. A nine-coefficient motion
model, fitted globally and per task, sets how it moves, and a rigid-body fit makes the predicted container motion a
rigid transform.}

\textbf{Results.} On validation the module beats \pw (\ptwo{5.67} against 6.39\cm), so it ran on test: container error \ptwo{2.80}
against 3.51\cm (\ptwo{$-$20\%, $[-1.22, -0.26]$}), all-point error \ptwo{0.139} against 0.224\cm. Without its readings it has
\ptwo{3.05}\cm \supprevision{(an observed 8\% reduction with radar)}, \supprevision{and the unmodified frozen world model achieves 3.53\cm.} \ptwo{The variant without readings also
improves on \pw ($-$0.46\cm, $[-0.91, -0.13]$), but it never calls a container too heavy (0 of 74), so that
improvement comes from the module's motion model; the readings are what identify the heavy lifts and lower the
error on them from 5.52 to 3.79\cm.} \supprevision{It correctly identifies \ptwo{20} of the 74 lifts exceeding the payload limit, with \ptwo{9} false positives among the 241 lighter lifts;} the gain grows with weight (\ptwo{$+$3\% for 0--3\,kg, $-$36\% for 5--10\,kg, $-$62\%
above 10\,kg}). \ptwo{With the simulator's container labels and facts the same practice reaches 2.98\cm ($-$15\%): the labels no
longer buy a measurable improvement in the mean, although they raise the heavy containers identified from 20 to 27 of
74. Adding one stop 20\cm above the lid to that labelled configuration lowers the error to 2.45\cm ($-$30\%,
$[-1.97, -0.28]$) and finds 39 of the 74, with 7 false positives among the 241 lighter lifts; this interval excludes
zero but is twice as wide as the main result's.}
\supprevision{Real radar chips exhibit strong leakage at short ranges, which is not modelled in the simulation. Blanking the first 5\cm of each range profile during practice and testing yields a similar result} (\ptwo{2.83\cm, $[-1.19, -0.24]$} to \pw). \supprevision{These results are limited to simulated radar measurements, an imposed payload rule, and a test set of 35 lift events.}
\new{\Cref{fig:hidden} shows one test event and \cref{tab:hidden} the main numbers.}

\subsection{\texorpdfstring{\suppfix{Simulating the radio sensors}}{Simulating the radio sensors}}
\label{sec:radiosim}

\suppfix{\textbf{One framework, one layer of our own.} The geometry comes from an existing engine: Mitsuba~\cite{jakob2022mitsuba3},
the ray tracer that Sionna RT~\cite{hoydis2023sionna} is built on. It gives us ray--mesh intersection over the event's
own meshes --- the room, the furniture, the robot and the container --- with the contents as cuboids of a single
material. The radio layer on top of it is ours, because Sionna RT is a surface model: in its scenes the inside of an
object is air, whereas the quantity a palm radar measures is exactly the part of the wave that crosses the lid and
travels through the contents. Our layer shoots rays from the palm (30{,}000 at 60\,GHz, 60{,}000 for the
ultra-wideband band), follows reflection and transmission at every surface a ray meets, attenuates it inside each
material along the way, and sums the returns into the band's complex response, which an inverse Fourier transform turns
into the range profile. The palm-to-palm link needs no tracer: it is the direct path through the walls and the
contents, plus three paths that bend around the container~\cite{itu526}.}

\begin{figure*}[t]
\centering
\includegraphics[width=\textwidth]{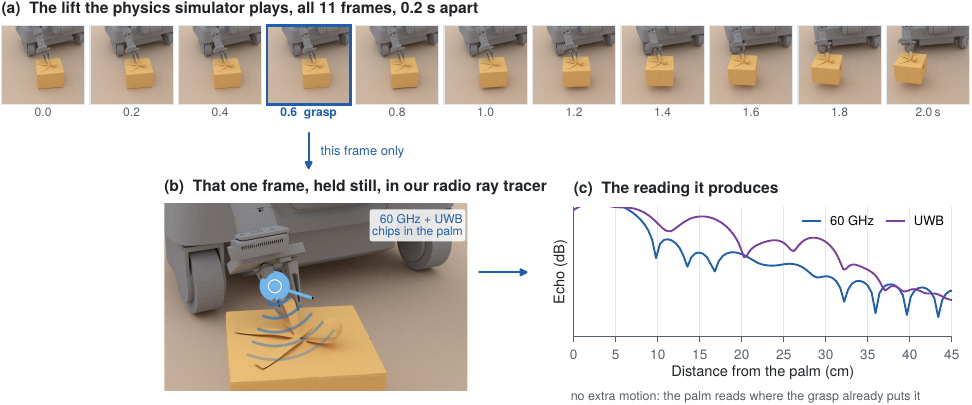}
\caption{\suppfix{\textbf{The two simulators of the hidden-contents study}, on one event of the test set (a closed gift
box: the event of \cref{fig:hidden}). (a)~The physics simulator plays the whole 2\,s lift, 11 steps 0.2\,s apart, and
the world model forecasts every point of all of them; the contents here are 3.5\,kg of glass, which the arm lifts.
(b)~A single frame of that clip --- the step at which the hand closes --- goes to the radio tracer, which holds the
scene still and traces the waves through the room, the robot, the container wall and the hidden contents.
(c)~The reading that comes back: echo against distance from the palm, in the two bands. The robot makes no motion to
sense, and nothing of the rest of the clip enters the reading.}}
\label{fig:twosim}
\end{figure*}

\suppfix{\textbf{One frame of the clip.} A reading is simulated on a single frame of the recorded clip: the frame at
which the hand closes on the container. The scene is that frame's geometry --- the room and its furniture, the robot in
its grasp pose, the container where it stands --- and the radio waves are traced through it with everything held still,
which is what a reading of a few milliseconds sees. The robot makes no motion to sense, so one frame carries all the
geometry a reading needs; the clip's other frames are used only for the lift that follows. \Cref{fig:twosim}
shows the whole path, from the clip to one reading.}

\suppfix{\textbf{Materials.} Permittivities are the standard values of ITU-R P.2040~\cite{itu2040}, with a Debye model
for water. The reflection and transmission coefficients are the closed-form expressions Sionna RT itself uses (the
single-interface and single-layer-slab forms of that recommendation), evaluated in double precision; unpolarised
quantities average the two polarisations in power. No quantity between the published tables and the range profile is
fitted to our data.}

\suppfix{\textbf{Checked against two independent references.} First, against Sionna RT's own coefficient routines: over
11 materials and 7 incidence angles from $0^\circ$ to $85^\circ$ the interface coefficients agree to $1.1\times10^{-4}$
relative in the worst case and the single-layer slab to $3.0\times10^{-4}$ over 6 materials and 4 thicknesses, the
residual being Sionna's single-precision arithmetic. Second, against \texttt{tmm}~\cite{byrnes2016tmm}, an independent
transfer-matrix implementation that is exact for layered media: a single interface agrees to $2.2\times10^{-12}$\,dB in
reflectance and transmittance for each polarisation, a container wall treated as a coherent slab to
$7.8\times10^{-14}$\,dB, and absorption per metre inside the contents to within 0.33\%. For a whole container
(air/wall/air/content/air/wall/air) the single forward ray the tracer carries differs from the exact coherent solution
by 0.43\,dB, of which 0.33\,dB is the incoherent reflection between the layers, predicted from the simulator's own
reflectances with nothing fitted; the unexplained remainder is at most 0.13\,dB, and at most 0.015\,dB for layers
thicker than 2\,mm. Third, internal controls: a block of vacuum placed inside a container changes the range profile by
0.0013\,dB, eleven times less than the chip's own run-to-run noise over six seeds (0.014\,dB); the echo falls in the
correct range bin for all 8 distances tested from 0.30 to 2.00\,m, with a sub-bin error of 0.06\cm rms; the two-way
loss through a container wall follows $40\log_{10}|T|$ to within 0.03\,dB over 102\,dB of dynamic range; and the
two-way loss per metre matches the value predicted from the permittivity to $-0.18\%$ in water, $+0.13\%$ in concrete
and $+3.5\%$ in packed paper.}

\suppfix{\textbf{What the simulator approximates.} Four approximations are worth stating. (i) The absolute radar
cross-section of a specular target is not converged in the number of rays (it grows by about 3\,dB per doubling), so
readings are comparable only at a fixed ray budget; every reading in this paper, in practice, validation and test
alike, uses the budget given above. (ii) Transmitted rays are not refracted at the surface they cross; this is exact at
normal incidence, which is how the lens radar meets a container face, and the echo from the far surface still falls
within one range bin of its predicted position. (iii) The palm's standoff is inside the far-field distance of the
30\,mm lens (0.37\,m), so the far-field radar equation over-predicts the absolute level of a reading. (iv) Room echoes
are not modelled for the palm-to-palm link; they arrive later than the paths that are. None of them changes the
comparison between one content and another, which is what the module learns from, and the leakage of real chips at
short range is treated separately in \cref{sec:hidden}.}

\subsection{\texorpdfstring{\supprevision{RoboTwin experimental setup and results}}{RoboTwin experimental setup and results}}
\label{sec:robotwin_supp}
\supprevision{This section describes the experimental protocol for \cref{sec:robotwin}.} Before the first \llm call, a protocol fixed the data, the stages, the metric and the
rule for using the test set. \suppfix{Three addenda, each written before the run it describes, record the later
decisions: the validation gate after stage~1's test, the fourth stage with its redrawn practice clips, and the
decision to test that stage.}
The protocol was recorded together with the checksums of the code, the clip files and every frozen program.

\textbf{Data and splits.} The release~\cite{robotwin2} holds 27{,}500 episodes of 50 tasks, each in a \emph{clean} and
a \emph{randomised} condition, and prescribes no split. \unitas's released trainer assigns whole episodes to train,
validation and test by a hash of their path with a fixed seed; we recomputed that assignment and use its 550 held-out
episodes as \Tset. Practice (500 episodes: 2 clean and 8 randomised per task), the case library (1{,}500 episodes \new{drawn; the final library holds 3{,}340 clips from 1{,}374 of them}) and
our own validation set (500 episodes) are drawn from the remaining episodes, outside the hold-out of every source
ordering the trainer could have used; no episode appears in two sets. \suppfix{The validation set is the 180
contamination-check episodes (below) together with 320 drawn anew, not 500 plus a further 180.}

\textbf{Clips.} Every clip is built once, by \unitas's own reader, in its model frame and with its settings: the window
of 20 recorded frames (1.2\,s at the recording rate) that its trainer selects near the middle of an episode, points
back-projected from the head camera's depth with the robot's own pixels removed, thinned on a 1.5\cm voxel grid
(2{,}016 points per clip on average), \supprevision{and ground-truth motion computed from the simulator's part poses.} The same clip
object is given to \unitas and converted for our program, which sees the points, their colours and normals, the planned
poses and open commands of both grippers, the arm joints, 40 points on the grippers, and the task id --- no images, no
language instruction and no robot history. Our program's 11 steps are the recorded frames $0,2,\dots,20$, so the frames
at which \unitas is scored (4, 8, 12, 16, 20) are also steps of ours.

\begin{figure*}[t]
\centering
\includegraphics[width=\textwidth]{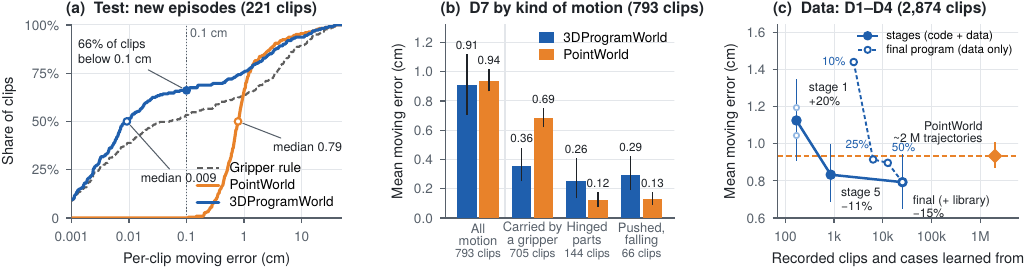}
\vspace{-1.6em}
\caption{\textbf{Precision, kinds of motion and data.} (a) Distribution of the per-clip moving error on \Tset (new
episodes): \supprevision{the program achieves an error below 0.1\cm on 66\% of clips, whereas \pw does so on none.} (b) Mean moving error on \D{7} by kind
of motion: the program halves \pw's error on carried objects; \pw is better on hinged and pushed ones. (c) Mean moving
error against the recorded clips and cases learned from (\D{1}--\D{4}, 2{,}874 clips). \suppfix{Along the solid
line both the code and the data change, because each stage is a different program; along the dashed line only the data
changes, the final program's code being held fixed and re-learned from 10\%, 25\% and 50\% of its data. The two lines
meet at 100\%, where they are the same program.} \suppfix{\pw is shown for comparison in every panel.}}
\label{fig:results}
\vspace{-0.4em}
\end{figure*}

\textbf{Metric.} \unitas's Table~4 metric, with one scorer for both methods: within a clip a point is \emph{moving}
when its true position leaves its step-0 position by more than 1\cm at any of the 20 frames; Moving ADE is the mean
Euclidean error over the valid moving point-frames at the frames 4, 8, 12, 16 and 20, Static ADE the same over the
still points, Moving FDE the moving error at frame 20, and Acc@1\cm the share of moving point-frames with an error of
at most 1\cm. Clip values are averaged within each task and scene condition and then equally over these groups, and
clips without a moving point are left out of the moving metrics. Reproducing \unitas's numbers on our clips from its
saved predictions agreed to $2\times10^{-7}$\cm.

\textbf{\unitas as a baseline.} The released scene-flow checkpoint (verified by its published checksum) with its
Florence-2 encoder, run as released except that the scene flow is conditioned on the recorded gripper motion through
the decoder's own input for it, as \unitas's own scene-prediction evaluation does; no weight and no other input was
changed. On our clips it reaches 0.548\cm moving ADE, against the 0.427 it reports on its own, unreleased test clips.

\textbf{Contamination check.} \unitas does not state which episodes it trained on. We therefore ran it on 60 episodes
of each of two further hold-out orderings and on 60 episodes it certainly trained on: its moving error is 0.468, 0.668
and 0.690\cm respectively. \supprevision{Thus, this check does not show lower mean error on the episodes known to be included in its training data. Nevertheless, overlap between \unitas's training data and our test episodes cannot be ruled out, and the effect of such overlap cannot be established from these comparisons alone.}

\textbf{Stages.} Four stages, each starting from the frozen program of the previous one, with the practice loop of
\cref{sec:loop} unchanged and no simulator: (1) 12 rounds on 785 practice clips, \$20.93; (2) failure-focused
feedback, probes with the notebook and the case memory, 12 rounds, \$25.12; (3) the simulator's scene structure on
every practice clip and a library of 2{,}390 clips from 1{,}272 further episodes, 8 rounds, \$21.14; (4) the practice
clips redrawn by the benchmark's own rule --- the middle window of each practice episode, scored with the benchmark's
averaging, with the earlier windows kept for learning only --- and the library extended to 3{,}340 clips, 11 rounds,
\$38.41 (the stage stopped at its cost cap). The first three stages improved the practice score (0.691, 0.685, 0.649)
but not the validation error (1.607, 1.616, 1.693\cm): their practice clips were spread over each episode, while the
benchmark scores one window near its middle, where the decisive moment of a task happens. Stage~4, which removes that
mismatch, reaches 0.343\cm on practice and 1.057\cm on validation.

\textbf{Use of the test set.} Two programs were run on \Tset, each once: the first stage (0.923\cm) and the final one
(0.411\cm, \cref{tab:robotwin}). \suppfix{The first stage was tested before any validation gate existed: the original
protocol ran one test after stage~1, and the gate below was written into the first addendum afterwards, together with
the validation set itself. Stages~2 and~3 did not pass that gate and were never tested.} \new{The first stage, scored as in \cref{tab:robotwin}: $\Delta$ to \unitas $+$0.38\cm
$[+0.01, +0.78]$, static error 0.014\cm, final-frame error 1.293\cm, Acc@1\cm 78.0\%, lower error on 66\% of the clips.} The rule fixed in the protocol was to test only a stage whose validation
moving error was below \unitas's 1.053\cm. Stage~4 reached 1.057\cm, which misses that rule by 0.004\cm. It did have the lower static error (0.004 against 0.059), the lower final-frame error and the higher Acc@1\cm, and the lower
error on 81\% of the validation clips. We recorded this deviation, and the decision to test it, before the run.

\section{\texorpdfstring{\supprevision{Detailed analysis, failure cases and per-task results}}{Detailed analysis, failure cases and per-task results}}
\label{sec:analysis_part}
\supprevision{This section provides additional quantitative and qualitative analyses, including failure cases and per-task performance.}

\subsection{\texorpdfstring{\new{Analysis and qualitative results}}{Analysis and qualitative results}}
\label{sec:analysis_supp}
\supprevision{We expand the analysis in \cref{sec:reading} by separating motion categories and examining the distribution of prediction errors.}

\begin{figure*}[t]
\centering
\includegraphics[width=\textwidth]{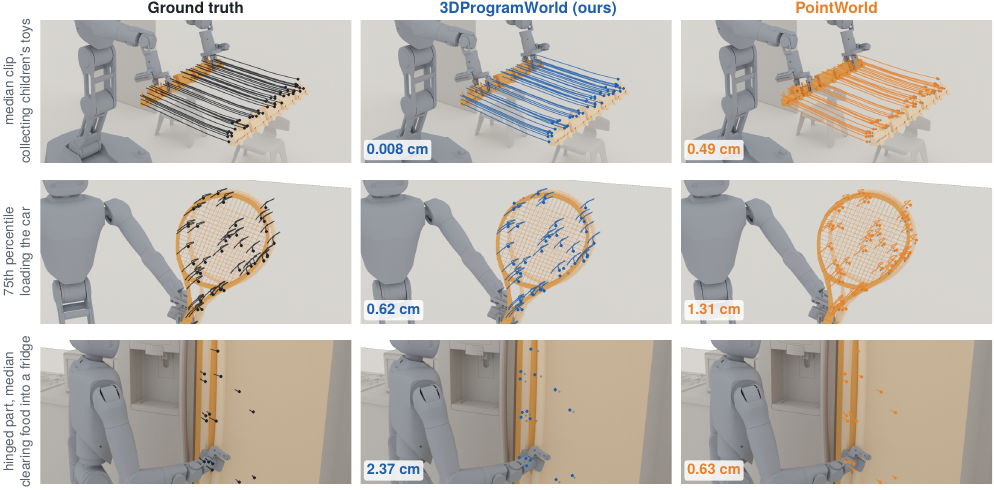}
\vspace{-1.5em}
\caption{\textbf{Forecasts of 2\,s of motion on new episodes} (\Tset), rendered from the restored simulator state: the
robot and the objects at the first step; light: the moving parts' true position 2\,s later. Tracks of the same sampled
moving points: the truth (left), \method (middle) and \pw (right); grey dots: the true end positions. Rows: the clips at
the median and the 75th percentile of \method's error among clips with motion above 5\cm, and the median clip in which a
hinged part moves. Numbers: per-clip moving error. Clips above 5\cm are in \cref{fig:failures_test}.}
\label{fig:qual}
\vspace{-0.6em}
\end{figure*}

\textbf{Kinds of motion} (\D{7}, \cref{fig:results}b). The program halves \pw's error on objects carried by a gripper
(705 clips: 0.36 against 0.69\cm, $[-0.45, -0.20]$), whereas \pw is better on hinged parts ($+$0.13, $[+0.05, +0.24]$) and
on pushed, tipped or falling objects ($+$0.16, $[+0.09, +0.26]$). \supprevision{Here the input gripper poses are the executed poses, so correctly identifying a rigidly carried object allows exact rigid transport. Nevertheless, an oracle with knowledge of which object each gripper carries has nearly twice the mean error of our program} (1.70 against 0.91\cm).

\textbf{\new{Forecasts and failure cases}} (\cref{fig:results}a, \cref{fig:qual}). On \Tset the program is below 0.1\cm on 146 of the 221 clips and
between 0.1 and 1\cm on 21. On 32 clips (14\%) its error is 1--5\cm{} --- 15 in which the robot only carries objects, 9
with a hinged part, 8 with an object that is pushed or falls --- and \pw is better on 24 of them (\cref{fig:qual},
bottom: a fridge door, 2.37 against 0.63\cm). The 22 clips above 5\cm (10\%) are misreadings of the scene, in which the
program commits to a wrong reading of which part moves and how (\cref{sec:failures_supp}); they produce 79\% of its mean
(0.45\cm without them) and are hard for \pw too (median 7.5\cm on these clips; the program 13.1\cm). \supprevision{On \D{7}, the program achieves a lower mean moving error in 23 of the 41 evaluated tasks.}

\subsection{\texorpdfstring{\supprevision{Additional ablation results}}{Additional ablation results}}
\label{sec:ablation_supp}
\supprevision{The following results complement \cref{sec:ablation} and the protocols in \cref{sec:setup_part,sec:exp_part}.}

\supprevision{\textbf{Practice stages and learning from data.} On BEHAVIOR-1K, the moving error on \D{1}--\D{4} is 20\% above \pw's after stage~1 (169 clips) and 11\% below after stage~5 (853 clips); the library of 24{,}394 cases reduces the error by a further 5\% (\cref{fig:results}c). On RoboTwin, stage~1 achieves 0.923\cm against \unitas's 0.548\cm; subsequent stages improve accuracy, including the change to the benchmark's clip-selection rule (\cref{sec:robotwin_supp}). Retraining the fixed final program on 10\%, 25\% and 50\% of its practice and library episodes yields errors of 1.44, 0.92 and 0.90\cm, respectively, each significantly above the 0.79\cm obtained with all data. Without training data, the program predicts no motion (13.1\cm).}

\supprevision{\textbf{Designer and learner.} On \Tset, the nearest-clip learner and point network achieve 4.92 and 9.35\cm, respectively, with paired differences relative to \pw of $+$2.79\cm ($[+0.97,+5.18]$) and $+$7.23\cm ($[+5.80,+8.93]$). These generic learners receive the recorded clips and experimental outcomes but not the additional case library. In the matched stage-1 comparison, designer-only programs achieve 2.37\cm versus 2.02\cm for programs with data ($+$0.34\cm, $[-0.18,+0.91]$). Their error on the 2{,}874 clips of \D{1}--\D{4} is 12\% higher ($+$0.14\cm, $[+0.04,+0.25]$). The budget-matched LLM learner remains at 2.43--2.48\cm across the five checkpoints, 0.51--0.57\cm above \method, with paired confidence intervals excluding zero.}

\supprevision{\textbf{Experiments on edited plans.} \suppfix{The effect of the simulator is isolated within a single stage: the two arms of this ablation differ only in whether the designer could run experiments, three runs per arm were frozen, and each ran once on the edited plans.} The matched stage-1 programs developed with simulator experiments achieve lower errors than those developed without them on both edited-plan evaluations: 6.66 versus 10.90\cm ($-$39\%, $[-5.34,-3.05]$) and 5.85 versus 8.11\cm ($-$28\%, $[-2.94,-1.66]$), respectively. They also achieve lower errors than \pw (9.75\cm, paired difference $[-4.49,-1.54]$; 6.92\cm, $[-1.99,-0.21]$). Removing experimental outcomes from the first stage-1 run largely eliminates its improvement. The gains arise primarily from release interventions (13.2 versus 25.0\cm for early release, \pw: 22.9\cm; 9.3 versus 14.1\cm for later release, \pw: 12.2\cm). In contrast, \pw is more accurate when the arm, base or robot stops or the plan slows down (2.1--2.3 versus 2.8--3.5\cm); increasing plan speed changes the comparison little. The final program retains only part of the stage-1 improvement (9.32 and 7.13\cm).}

\begin{table*}[!t]
\centering
\footnotesize
\setlength{\tabcolsep}{5pt}
\caption{\supprevision{\textbf{Contributions of practice components.}} Mean moving error (cm) of every frozen program on the development sets; ``no exp.\ data'': the same code learned without its experiment
outcomes; ``--'': not evaluated (a set drawn after the program was tested). \suppfix{Errors on edited plans are reported separately in \cref{sec:ablation_supp}.}}
\label{tab:ablation}
\begin{tabular}{@{}lccccccc@{}}
\toprule
Moving (cm) & \D{1} & \D{2} & \D{3} & \D{4} & \D{5} & \D{6} & \D{7} \\
\midrule
Gripper rule & 1.90 & 2.81 & 2.60 & 2.48 & 2.34 & 2.67 & 2.55 \\
\quad with true objects & 1.48 & 2.30 & 1.99 & 1.96 & 1.81 & 2.19 & 2.03 \\
\pw & .879 & .975 & .915 & .940 & 1.04 & .927 & .940 \\
\multicolumn{8}{@{}l}{\textit{Stage 1 (169 clips)}} \\
\quad with simulator (3 runs) & .832 & 1.19 & 1.13 & 1.19 & -- & -- & -- \\
\quad without (\nexp, 3 runs) & .786 & 1.11 & 1.20 & 1.26 & -- & -- & -- \\
\quad run 1, no exp.\ data & .787 & 1.02 & 1.04 & 1.03 & -- & -- & -- \\
\multicolumn{8}{@{}l}{\textit{Larger practice set}} \\
\quad + probes, memory (st.\,5) & .652 & .865 & .908 & .817 & .921 & .976 & -- \\
\quad\quad no exp.\ data & .645 & .855 & .955 & .817 & .883 & -- & -- \\
\quad stage 6 (st.\,5 code, +37 exp.) & .627 & .868 & .848 & .776 & .842 & .957 & .936 \\
\ourrow \quad + library (\method) & .612 & .840 & .864 & .765 & .844 & .866 & .909 \\
\bottomrule
\end{tabular}

\vspace{-0.6em}
\end{table*}

\supprevision{\textbf{Experiments on recorded plans.} Stage-1 runs with and without experiments attain comparable moving errors on recorded plans (1.12 versus 1.13\cm, $[-0.08,+0.07]$). Removing experimental data reduces the error of the first stage-1 program by 0.13\cm ($[-0.20,-0.06]$), and has no measurable effect at stage~5. Thus, these experiments primarily improve prediction under edited plans rather than recorded plans. Subsequent stages introduce probes, case memory and the library; the final program improves upon stage~5 on \D{5} and \D{6} (\cref{tab:ablation,fig:results}).}

\subsection{Failure cases}
\label{sec:failures_supp}
\begin{figure*}[!ht]
\centering
\includegraphics[width=\textwidth]{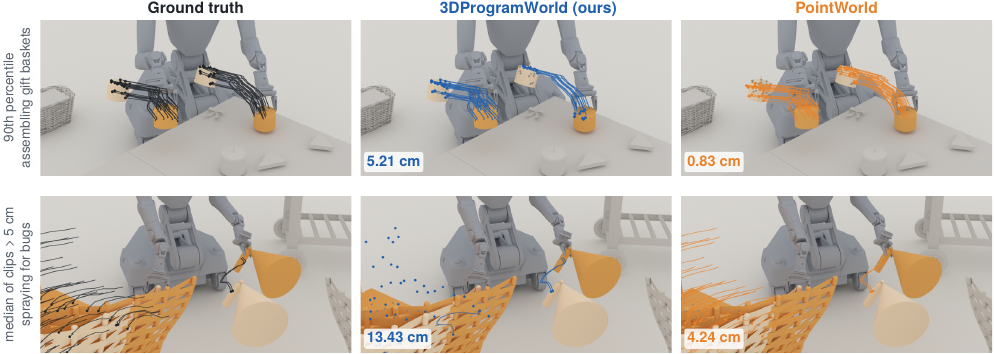}
\caption{\textbf{Failures on \Tset} (new episodes), drawn as in \cref{fig:qual}: the clip at the 90th percentile of the
program's error among clips with motion above 5\cm, and the median of the 22 clips with an error above 5\cm.}
\label{fig:failures_test}
\end{figure*}

On \Tset, 22 of the 221 clips (10\%) have a moving error above 5\cm (\pw: 17), and they produce 79\% of the
program's mean. By the kinds of motion in the clip, 9 involve a hinged part, 5 only carried objects, 4 an object that is
pushed or falls, and 4 both carried and pushed objects; \pw is better on 17 of them, but its median on these clips is
7.5\cm (the program's 13.1\cm). \Cref{fig:failures_test} shows the 90th-percentile clip of the main figure's draw and
the median of the 22 clips. \suppfix{The largest errors are shared with \pw: on seven of the program's eight worst
clips the two methods differ by at most 1.5\cm (38.63 against 38.67\cm on the worst clip, 17.31 against 17.24\cm on
the seventh), and only one of the eight is markedly easier for \pw (15.48 against 5.37\cm). Five clips exceed 20\cm
for each method and none exceeds 50\cm; four of the seven shared failures belong to a single task. The tail is
therefore dominated by clips that neither method forecasts.}

%

\subsection{Per-task results}
\label{sec:pertask}
\begin{figure}[!ht]
\centering
\includegraphics[width=0.6\textwidth]{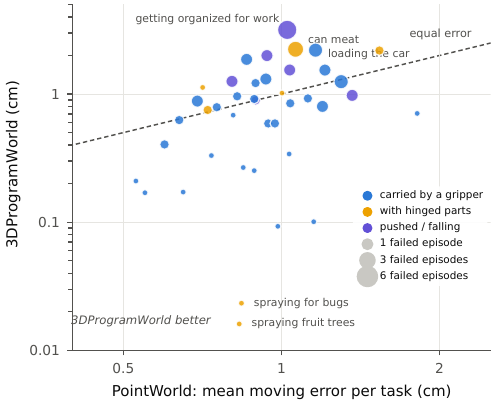}
\caption{\textbf{Per task} (\D{7}, about 20 episodes each): mean moving error of \pw against \method; colour:
the task's dominant kind of motion; size: episodes with an error above 5\cm. Below the diagonal \method is better.
\supprevision{\method achieves a lower mean moving error in 23 of the 41 tasks.}}
\label{fig:tasks}
\end{figure}

\Cref{fig:tasks,tab:tasks} give the mean moving error per task on \D{7}. The program has the lower mean in 23
of 41 tasks (on \emph{sorting vegetables} by 0.0004\cm). \supprevision{For the two spraying tasks, in which the robot carries an articulated atomizer, moving error is below 0.1\cm on 18 of 19 and 18 of 18 clips, respectively. Tasks with the most failures predominantly involve hinged parts or pushing.}
\begin{table*}[!ht]
\centering
\footnotesize
\setlength{\tabcolsep}{8pt}
\caption{\textbf{Per task on \D{7}}: clips, mean moving error (cm) of \method and \pw, and the number of clips
of \method below 0.1\cm and above 5\cm; sorted by the difference.}
\label{tab:tasks}
\begin{tabular}{@{}lr >{\columncolor{cOursRow}}r rrr@{}}
\toprule
Task & clips & \method & \pw & $<$0.1\cm & $>$5\cm \\
\midrule
putting\_dishes\_away\_after\_cleaning & 20 & 0.71 & 1.81 & 13 & 0 \\
tidying\_bedroom & 20 & 0.10 & 1.15 & 19 & 0 \\
putting\_shoes\_on\_rack & 20 & 0.09 & 0.98 & 19 & 0 \\
spraying\_for\_bugs & 19 & 0.02 & 0.84 & 18 & 0 \\
spraying\_fruit\_trees & 18 & 0.02 & 0.83 & 18 & 0 \\
sorting\_household\_items & 20 & 0.34 & 1.03 & 16 & 0 \\
attach\_a\_camera\_to\_a\_tripod & 20 & 0.25 & 0.89 & 17 & 0 \\
collecting\_childrens\_toys & 20 & 0.27 & 0.85 & 17 & 0 \\
moving\_boxes\_to\_storage & 20 & 0.17 & 0.65 & 18 & 0 \\
bringing\_in\_wood & 20 & 0.33 & 0.74 & 16 & 0 \\
clean\_up\_your\_desk & 20 & 0.80 & 1.20 & 14 & 2 \\
preparing\_lunch\_box & 20 & 0.98 & 1.36 & 13 & 2 \\
cleaning\_up\_plates\_and\_food & 19 & 0.59 & 0.97 & 11 & 1 \\
putting\_away\_Halloween\_decorations & 20 & 0.17 & 0.55 & 17 & 0 \\
picking\_up\_trash & 20 & 0.59 & 0.94 & 12 & 1 \\
wash\_a\_baseball\_cap & 20 & 0.21 & 0.53 & 16 & 0 \\
hiding\_Easter\_eggs & 20 & 0.92 & 1.12 & 13 & 1 \\
setting\_mousetraps & 20 & 0.40 & 0.60 & 17 & 1 \\
freeze\_pies & 20 & 0.85 & 1.04 & 6 & 1 \\
cook\_bacon & 20 & 0.68 & 0.81 & 9 & 0 \\
outfit\_a\_basic\_toolbox & 20 & 1.25 & 1.30 & 13 & 3 \\
boxing\_books\_up\_for\_storage & 18 & 0.63 & 0.64 & 13 & 1 \\
sorting\_vegetables & 20 & 0.89 & 0.89 & 3 & 1 \\
cook\_hot\_dogs & 19 & 1.02 & 1.00 & 11 & 0 \\
set\_up\_a\_coffee\_station\_in\_your\_kitchen & 20 & 0.75 & 0.72 & 14 & 1 \\
assembling\_gift\_baskets & 20 & 0.92 & 0.89 & 13 & 1 \\
putting\_up\_Christmas\_decorations\_inside & 20 & 0.79 & 0.75 & 13 & 1 \\
wash\_dog\_toys & 20 & 0.96 & 0.82 & 11 & 1 \\
setting\_the\_fire & 20 & 0.88 & 0.69 & 15 & 2 \\
clean\_boxing\_gloves & 19 & 1.22 & 0.89 & 10 & 1 \\
carrying\_in\_groceries & 20 & 1.54 & 1.21 & 10 & 2 \\
clearing\_food\_from\_table\_into\_fridge & 20 & 1.31 & 0.93 & 10 & 2 \\
rearranging\_kitchen\_furniture & 20 & 1.13 & 0.71 & 10 & 0 \\
picking\_up\_toys & 20 & 1.26 & 0.80 & 12 & 2 \\
storing\_food & 20 & 1.54 & 1.04 & 13 & 2 \\
make\_microwave\_popcorn & 10 & 2.19 & 1.54 & 4 & 1 \\
bringing\_water & 20 & 1.87 & 0.86 & 13 & 2 \\
loading\_the\_car & 20 & 2.20 & 1.16 & 10 & 3 \\
hanging\_pictures & 11 & 2.00 & 0.94 & 8 & 2 \\
can\_meat & 20 & 2.24 & 1.06 & 9 & 4 \\
getting\_organized\_for\_work & 20 & 3.17 & 1.03 & 8 & 6 \\
\bottomrule
\end{tabular}

\end{table*}

\section{\texorpdfstring{\supprevision{Additional qualitative results}}{Additional qualitative results}}
\label{sec:vis_part}
\begin{figure*}[!ht]
\centering
\includegraphics[width=0.9\textwidth]{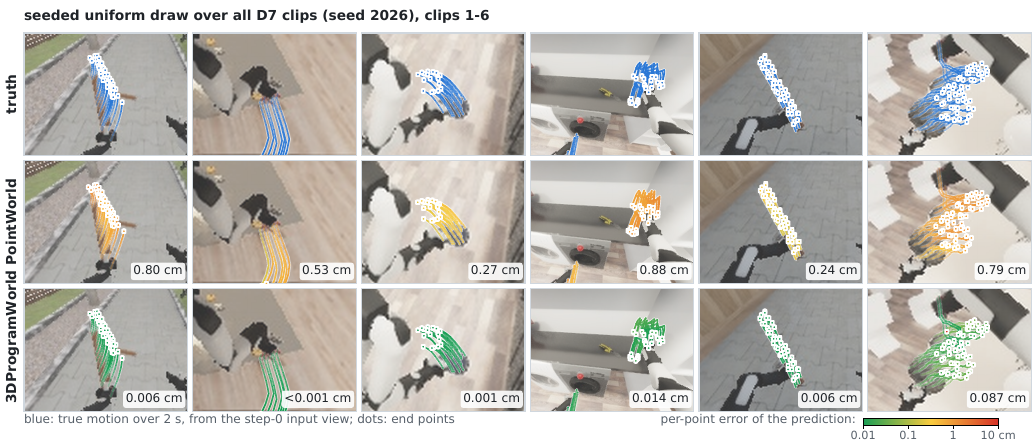}\\[2pt]
\includegraphics[width=0.9\textwidth]{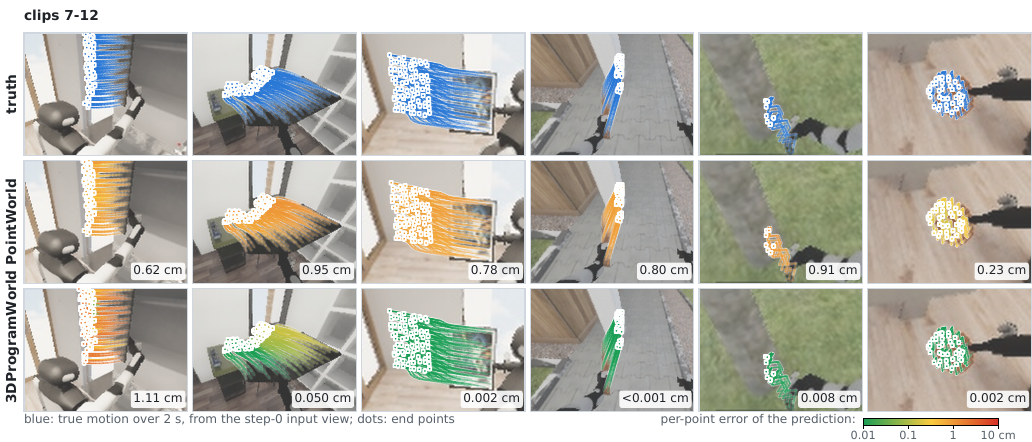}
\caption{\supprevision{\textbf{Twelve sampled development-set clips}} (\D{7}, seeded uniform draw), on their step-0 input images. Blue:
true motion over 2\,s; predictions coloured by each point's error (log scale); numbers: per-clip moving error.}
\label{fig:more}
\end{figure*}

\Cref{fig:more} shows twelve \D{7} clips of a seeded uniform draw over all 793 clips (seed 2026, no motion
threshold; one drawn clip with only 14 moving points in either input view was skipped: \method 0.013, \pw 0.52\cm), \supprevision{rendered using the convention in \cref{fig:qual}.} The program is below 0.1\cm on eleven of them; on the door of clip~7 \pw is better (0.62
against 1.11\cm).

\section{\texorpdfstring{\supprevision{Practice stages and the simulator}}{Practice stages and the simulator}}
\label{sec:program_part}
\supprevision{This section describes the generated world model, practice stages, simulator calibration, preliminary experiments, and the auxiliary data available during learning.}

\subsection{\texorpdfstring{\new{Practice stages and curves}}{Practice stages and curves}}
\label{sec:curves}
\new{\textbf{Stages on BEHAVIOR-1K.} Practice ran in seven stages, each starting from the best version so far, with all
earlier experiments. The practice set holds 169 recorded clips (one per episode, 43 tasks) and, from stage~3 on, 684
further 2-s moments of these and three more episodes (853 clips of 172 episodes), half of them with a moving hinged
part or a turning object. The stages add, in turn: (1) 12 rounds on the 169 clips; (2) failure-focused feedback; (3) the
larger set; (4) probes and the notebook; (5) the case memory; (6) the scene structure; (7) a library of 24{,}394
recorded cases from 6{,}100 further training-split episodes, never a test or practice episode --- 45 rounds and 481
experiments in all, for \$165.}

\begin{figure}[!ht]
\centering
\includegraphics[width=0.48\textwidth]{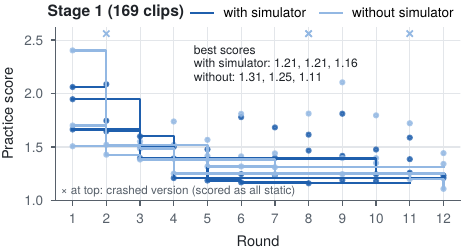}\hfill
\includegraphics[width=0.48\textwidth]{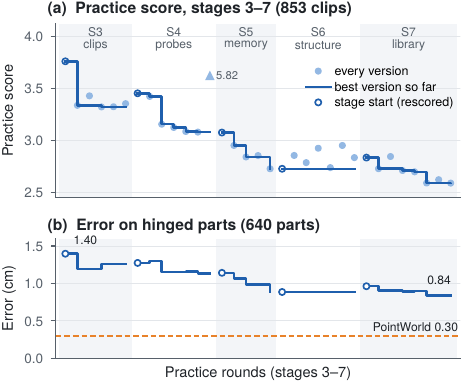}
\caption{\textbf{Practice.} Left: cross-validated practice score (moving $+\,5\times$ all-point error) of every version in
stage~1, three runs with and three without the simulator (dots: rounds; lines: best so far). Right: (a) best score
so far in stages 3--7 on the larger practice set, which over-samples hinged and turning motion; each stage starts from
the best earlier version, scored again on the current data, so a stage can start above the previous stage's best;
(b) practice error on hinged parts. Stage~2 (failure-focused feedback, 169 clips) did not improve on stage~1.}
\label{fig:practice_supp}
\end{figure}

\Cref{fig:practice_supp} shows the cross-validated score of every version the \llm wrote. In stage 1 the first run with the
simulator reached a lower best score than the first run without it (over three runs per arm the best scores are
1.21, 1.21, 1.16 with and 1.31, 1.25, 1.11 without, and the test errors do not differ); on the larger, door-rich practice set each stage with
probes, case memory or the library lowered the best score, while stages with failure-focused feedback or scene
structure did not. On this practice set \pw's score is lower than the program's, because hinged and turning motion is
over-sampled.

\subsection{\texorpdfstring{\supprevision{Simulator calibration}}{Simulator calibration}}
\label{sec:lab_supp}
Saved simulator states do not store which object a gripper holds, so the lab must re-establish grasps when it
restores a clip. Before practice, every one of the 169 recorded practice clips is replayed unedited with each
candidate repair: the object whose recorded motion is nearest to the gripper (\emph{flow}); the lowest object among
those that follow the gripper, \ie the support that carries the others, attached when it starts to follow
(\emph{carrier}) or when the gripper closes (\emph{carrier-cmd}); and what the simulator finds between closed
fingers (\emph{sim}). The best repair is then also tried with the arms driven by their own controllers instead of
being set kinematically (\emph{ctrl}), and with a soft start that damps object velocities in the first 0.2\,s
(\emph{settle}). The replay closest to the recording (mean error on the recorded moving point-times) is kept. A
final \emph{freeze test} replays the clip with the whole robot frozen: an object that follows a gripper in the
recording must then stay put, otherwise the repair holds the wrong object.

A clip allows experiments unless (i) its simulator fails, (ii) its best replay explodes (error above half the mean
displacement of its moving points plus 2\cm), or (iii) the freeze test drops a followed object by more than 5\cm. The
rule was fixed before calibration, and every clip's replay error is shown to the \llm in the clip catalogue.

\paragraph{Result.} 157 of 169 clips allow experiments. The kept configuration is \emph{flow} on 102 of them, \emph{sim}
on 25, \emph{sim}+\emph{ctrl} on 9, \emph{carrier} on 8, \emph{carrier}+\emph{ctrl} on 6, \emph{flow}+\emph{ctrl} on
4, and another combination on 3. With \emph{flow} alone (the repair of the first lab), the median replay error over
these clips is 0.53\cm (mean 0.92\cm, 13 clips above 2\cm); with the kept configuration it is 0.47\cm (mean
0.69\cm, 6 clips above 2\cm), while their moving points travel 13.2\cm on average. On the 60 clips where an object
follows a gripper, the freeze test drops it by at most 1.78\cm (median 0.01\cm). The 12 excluded clips are eight
whose replay explodes (small objects in tight contact, such as a pen in a pencil case or a pizza slice on a plate; one
of them also fails the freeze test), two whose simulator crashes on every attempt, and two without raw simulator
states; they remain recorded practice clips. Contact-rich clips are not always repeatable across simulator sessions,
which is one reason the replay used for anchoring (\cref{eq:anchor}) runs in the same session as the
edit.

\section{\texorpdfstring{\supprevision{Use of AI and the designer prompt}}{Use of AI and the designer prompt}}
\label{sec:cost_part}
\supprevision{This section reports the use of AI tools and the verbatim designer prompt.}

\subsection{Use of AI}
The \llm wrote every world-model program evaluated in the paper, as the method requires. Coding assistants helped build
the lab and the analysis scripts\new{, wrote the GPU version of the program's forest evaluation} and drafted the text.

\subsection{\texorpdfstring{\supprevision{Designer prompt}}{Designer prompt}}
\label{sec:brief}
Below is the brief of the last practice stage, verbatim, with the first entry of its catalogue of 853 practice
clips. Earlier stages had a subset of its sections. Stage 1 had none of \emph{Deliberate practice},
\emph{Memory of cases}, \emph{Practising like an engineer}, \emph{Structure from the simulator} and \emph{Case
library}, and its catalogue listed the 169 recorded clips. The sections were then added in turn: \emph{Deliberate
practice} in stage 2 and its scoring note in stage 3, \emph{Practising like an engineer} in stage 4, \emph{Memory of
cases} (with the reworded rule 1) in stage 5, \emph{Structure from the simulator} in stage 6 (its last two sentences
on the axis convention from the third round), and \emph{Case library} in stage 7. The \nexp variant removes the section on experiments and
every mention of experiments in the feedback. The reference score of \pw quoted in \emph{Score} is the one on the 169
recorded clips; the feedback reports \pw's exact scores on the current practice set.

\suppfix{The brief itself begins below; it ends where the rule closes at the end of the appendix.}

\begin{lstlisting}[basicstyle=\fontsize{6.2}{7.2}\selectfont\ttfamily, breaklines=true, columns=fullflexible,
  keepspaces=true, frame=lines, framesep=6pt, rulecolor=\color{black!45},
  title={\normalfont\itshape\small Designer brief, stage~7, verbatim.}]
You are a robot learning, by practice in a physics simulator, to predict how a scene will move. You will write
the complete prediction program yourself. Write careful, correct, efficient Python: numpy, scipy, math, itertools,
collections, functools, heapq and bisect only.

## The task
BEHAVIOR-1K household scenes (tidying, cooking, opening doors and drawers, carrying boxes...) with a two-armed mobile
robot (R1: a torso, two 7-joint arms, a parallel two-finger gripper on each arm). A clip is 2 s: steps 0..10, 0.2 s
apart. At step 0 the program sees the scene as 3D points and knows the robot's PLANNED motion for steps 0..10. It must
predict where every scene point will be at steps 1..10. Nothing else is given: no object names, no segmentation, no
labels. Everything (finding objects, deciding what moves and how, moving the points) is up to your program.

## Your module
    def learn(practice):      # -> state (any picklable Python/numpy object)
    def predict(state, inputs):   # -> numpy array (11, N, 3): predicted positions; row 0 must equal inputs["points"]

`inputs` (metres, one robot-centred frame shared by points, poses and cameras):
  points (N, 3) float32          scene points at step 0 (the robot's own body is not included)
  colors (N, 3) float32          RGB in 0..1;   normals (N, 3) float32  unit surface normals
  cameras: list of 2 dicts       rgb (180, 320, 3) uint8, depth (180, 320) float32 (m), intrinsic (3, 3),
                                 extrinsic (4, 4) (camera-from-frame transform), images at step 0
  left_gripper_pose, right_gripper_pose (11, 4, 4) float32   planned gripper (tool) poses at steps 0..10 (all zeros
                                 when that hand is not part of the clip's record)
  left_gripper_open, right_gripper_open (11,) float32        planned gripper command per step: 1 open, 0 closed
  joints (11, 22) float32 or None                            planned joint positions, in this order: torso_joint1-4,
                                 then left_arm_joint1, right_arm_joint1, ..., left_arm_joint7, right_arm_joint7, then
                                 left_gripper_finger_joint1, left_gripper_finger_joint2, right_gripper_finger_joint1,
                                 right_gripper_finger_joint2 (fingers in metres; they stop part-way on a grasped object)
  left_fingers, right_fingers (11, 2) float32                only in simulator experiments: the two finger positions
  robot_points (11, 220, 3) float32 or None, robot_points_exist (11, 220) bool   points on the robot's own body per step
  simulated_experiment: bool     True for your simulator experiments (there robot_points are None unless the plan is
                                 unedited, and joints are the recorded joints changed by your edit)
  task: str                      the household task's id (may be used only as a feature that carries to new episodes)

`practice` is a list of examples {"task", "source": "recorded" | "experiment", "edits", "inputs", "truth"} with
  truth: gt (11, N, 3) true positions, valid (11, N) bool (point-times that are scored), moving (11, N) bool (the
  scored point-times that truly move).
  "recorded" examples are the 853 recorded practice clips (about 20 per task: the 169 listed clips, one per practice episode, plus further moments of the same episodes); "experiment" examples are
  the outcomes of YOUR simulator experiments so far (the clip's recorded scene and plan, edited as you asked).

## Score
moving = mean distance (cm) between your prediction and the truth over the moving point-times of a clip (the official
metric of the PointWorld benchmark); all = the same over all scored point-times (punishes moving still things).
SCORE = mean over clips of moving + 5 x mean over clips of all; lower is better. Your module is scored on the recorded
practice clips by 5-fold cross-validation: learn on 4/5 (and the experiments made on those clips), predict the other
1/5. The final test uses clips of NEW episodes of the same tasks; the program then runs alone, frozen, with no access to
you. For reference, a learned 3D world model trained on two million trajectories (PointWorld) scores about moving 1.07,
all 0.13 on these practice clips.

## Experiments in the simulator
Each round you may ask for up to 20 experiments. An experiment takes a practice clip, starts the physics simulator
(OmniGibson, real physics) from the clip's exact step-0 state, runs the robot's recorded plan with your edits, and
records the outcome. The outcome is anchored to the recording: the simulator runs both the unedited and the edited
plan, and each object's recorded motion is changed by the difference between the two, so an unedited request returns
the recording itself and an edit adds exactly the change the simulator predicts for it. The catalogue gives each
clip's simulator fidelity (how far the simulator's own unedited replay is from the recording); clips marked [x] allow
no experiments. In an edited experiment a point counts as moving when it is at least 1 cm from its step-0 position.
You then see your module's prediction for the experiment next to the truth, and the outcome becomes a practice
example. Edits (steps 0..10; raw plan at 30 Hz):
  {"type": "gripper", "side": "left"|"right", "from_step": k, "command": "open"|"close"}   from step k the gripper is
        commanded open (it lets go) or closed (it grasps what is between its fingers, if anything)
  {"type": "freeze_arm", "side": s, "from_step": k}     that arm holds its step-k position from then on
  {"type": "freeze_base", "from_step": k}                the mobile base stops
  {"type": "freeze_robot", "from_step": k}               the whole robot holds still
  {"type": "speed", "factor": f}                         the plan is played f times faster (0.5..2)
  {"type": "move_object", "key": object_name, "dx": .., "dy": .., "dz": ..}   before the run, shift an object (m, frame
        axes); object names are listed below (the simulator's names; your program never sees names at test)
Fill unused fields of an edit with null. Several edits can be combined. Use experiments to test hypotheses about how
things move (when a held object follows the hand, what happens on release, doors, drawers, objects resting on others).

## Feedback
After every round you receive: the cross-validated scores next to PointWorld's; per-task errors; where your moving
error comes from (objects you left still that move, objects you moved wrongly, still objects you moved); your 15
worst practice clips with per-object observations; every experiment's outcome next to your prediction; and pictures
(camera image with the true motion next to your predicted motion) of your worst practice clips and of the experiments
you predicted worst. Study them like a scientist: find out why the program fails, and test your explanations.

## Deliberate practice
Most of your remaining error comes from a few practice clips where your program fails badly; the feedback lists them
every round with pictures, and tells you how much of your error they cause. At test, on clips of new episodes, such
rare large failures dominate the mean error. Concentrate your experiments on the clips and tasks where you fail: find
out what really happens there, change your program so that it handles those situations, and check that it still
gets right the clips it already gets right.

Scoring note: the score averages distances, so a confident prediction that turns out wrong costs much more than a
cautious one. When your program cannot tell which motion will happen, an intermediate prediction can have a lower
expected error than committing to one hypothesis.

## Memory of cases
Episodes of one task take place in the same room with the same furniture and objects. In practice, the same cabinet
doors, drawers, lids and appliances move again and again in different episodes (48 of the 56 hinged parts that move in
the practice clips do so in two or more episodes). Your program may store such cases from practice -- an object's
shape, its hinge or slide axis, and how it moved relative to the robot and its grippers -- and, at test, recognise the
same object in a new scene (for example by matching its shape) and reuse what it stored. Your simulator experiments add
further cases of the same objects under other robot motions.

## Case library (recorded cases of further episodes)
learn may take a second argument: def learn(practice, library). `library` is a list of about 24,000 recorded cases
from about 6,100 further episodes of the same 43 tasks -- never a test episode and never one of your practice episodes
-- with up to four non-overlapping 2-s windows per episode, each with object motion; about half were chosen because a
hinged part moves or an object turns by more than 30 degrees. A case is a dict: "task", "episode", "clip", "why"; the
robot's plan in the convention of inputs ("left_gripper_pose", "right_gripper_pose" (11, 4, 4), "left_gripper_open",
"right_gripper_open" (11,), "left_is_grasping", "right_is_grasping" (11,) whether the gripper holds something, "joints"
(11, 22), "base_pose" (11, 4, 4)); "parts": every part (one link of one object) that moves by at least 1 cm, as
{"object", "category", "link", "points" (<= 300, 3) at step 0, "colors" (uint8), "pose" (11, 4, 4): the part's pose at
every step, so a point x at step 0 is at pose[t] @ inv(pose[0]) @ x at step t, "max_disp_cm"}; "context": the parts
that stay still, {"points" (<= 1500, 3), "colors", "part" (index into "names"), "names"}. Frame: the robot frame of the
recording; a clip's inputs are in this frame shifted by inputs["shift"] (subtract it to compare). The library holds
what your practice clips cannot: the same doors, drawers, lids and objects of each room, seen moving many times under
many robot motions. Your program may index it in learn (state size and the time limit still apply) and, at test,
recall the cases most similar to the scene and plan it is given. Probes do not receive the library.

## Structure from the simulator (practice only)
Every practice example -- recorded clips and your experiments -- also carries `structure`, read from the simulator's
description of the scene at the clip's step 0. Test inputs never contain it: it is supervision for learning, like the
truth. structure = {"part_id": (N,) int, the simulator part (one link of one object) of every point; "parts": a list
over part ids of {"object": name, "category": str, "link": str, "mass": kg or None, "fixed_base": bool, "joint": None
or {"type": "revolute" | "prismatic", "axis": (3,) unit vector, "pivot": (3,) a point on the axis, in the frame of
inputs["points"], "q": the joint position at step 0 (rad or m), "lower", "upper": its limits}}}. Axis and pivot are
given at step 0 and move with the part's parent (a carried box carries its lid's hinge); q grows when the part turns
about the axis by the right-hand rule, or slides along it, relative to its parent. Use it to learn what
your program must read from the points alone at test: which points form one part, which parts are doors, lids or
drawers, where their hinges or slides are and how far they can still move, what is heavy, light or fixed. A memory of
cases can store a part's shape together with its true joint, so that a part recognised at test brings its hinge
with it, including parts that never moved in a practice clip. Probes receive `structure` too.

## Practising like an engineer
Every round has two steps. First you may run up to 4 probes: small debugging programs on practice clips you choose. A
probe's code is appended to your best module so far (so it can call that module's functions) and must define
probe(examples), which returns text (printed text is kept too). Each example is a dict: key, task, inputs (as in
predict), truth (gt, valid, moving) and, for debugging only, object_id (N,) the simulator object of every point and
object_names. A probe gets up to 6 practice clips and 180 s, and returns at most 4000 characters. Then you write the
next version: either complete code, or small edits applied to your best module so far (each edit replaces a text that
occurs exactly once in it). Keep a notebook (at most 3000 characters) of what you tried and what you learned; it is
shown to you in every later round. The version with the best cross-validated score so far is always your base.

## Rules
1. Learn only from `practice`. Test clips come from new episodes of the same tasks; your program may keep a memory of
what it learned from practice (for example a task's objects and how they moved) and reuse it on new episodes.
2. No file, network, OS or process access, no exec/eval/compile/open; imports as listed above.
3. learn under 15 minutes in total; predict under 20 seconds per clip (it gets no more). Deterministic.
4. Every round, return the complete module.

Return JSON (second step): {"plan": short description of the method, "changes": what changed, "notebook", "code": the
complete module or an empty string, "edits": [{"find", "replace"}] applied to your best module when code is empty, "experiments": [{"clip": practice clip key, "edits": [...], "why": hypothesis tested}]}.

## Practice clips (853): key [simulator fidelity, or x = no experiments] [task], number of points, simulator objects with
their step-0 centre (* = moves in the recording)
task-0000_episode_00000530-255:266 [simulator fidelity: replay error 0.6 cm on 8.4 cm of motion] [task-0000] 7564 pts; objects (* = moves in the recording): World__scene_0__coffee_table_koagbh_0__base_link__visuals@(0.15,0.15,0.02); World__scene_0__floors_ulujpr_0__base_link__visuals@(-0.09,-0.03,-0.40); World__scene_0__radio_89__base_link__visuals*@(-0.01,-0.14,0.35); World__scene_0__sofa_frlxgz_0__base_link__visuals@(-0.57,-0.59,-0.10); World__scene_0__room_light_eqbjaz_0__base_link__visuals@(0.10,-0.06,1.32)
... (853 clips in all)
\end{lstlisting}

\end{document}